\ifdefined\XeTeXversion
\RequirePackage[OT1]{fontenc}
\fi
\documentclass[journal]{IEEEtran}

\usepackage{amsmath,amssymb}
\usepackage{array}
\usepackage{bm}
\usepackage{booktabs}
\usepackage{graphicx}
\usepackage{url}
\usepackage{xcolor}
\usepackage{placeins}
\usepackage{stfloats}
\usepackage{algpseudocode}
\newcounter{algorithm}

\definecolor{bestgreen}{RGB}{0,158,72}
\definecolor{secondblue}{RGB}{0,102,214}

\title{EdgeVPS: A Satellite-Image-Aided Edge Visual Positioning System
for GNSS-Denied Flight}
\author{Chunyu~Li, Haolong~Wang, Chao~Chen, Junhui~Liu, Jiaqi~Jiang,
Jiayuan~Shan, Jianan~Wang, and Ziyang~Meng%
\thanks{Chunyu Li, Haolong Wang, Junhui Liu, Jiaqi Jiang, Jiayuan Shan, and Jianan Wang are with the School of Aerospace Engineering, Beijing Institute of Technology, Beijing 100081, China.}%
\thanks{Chao Chen and Ziyang Meng are with the State Key Laboratory of Precision Measurement Technology and Instruments, Department of Precision Instrument, Tsinghua University, Beijing 100084, China.}%
\thanks{\textit{Corresponding authors:} Ziyang Meng (ziyangmeng@tsinghua.edu.cn) and Jianan Wang (wangjianan@bit.edu.cn).}}

\begin{document}

\maketitle

\begin{abstract}
Navigating without global navigation satellite system (GNSS) updates
is challenging during takeoff and landing. At low altitudes, downward-facing
cameras cover little ground. Tilting a fisheye camera
forward extends coverage but increases viewpoint mismatch
with satellite imagery. EdgeVPS renders satellite views from the estimated
camera pose, selecting tiles by image scale and camera footprint.
Our dense-to-sparse distillation method transfers MINIMA-RoMa predictions
to LightGlue through quality-weighted soft assignments, preserving sparse
inference onboard. A verified homography assigns map coordinates
to existing visual--inertial odometry tracks. Covariance intersection
fuses subsequent observations without maintaining state--landmark
cross-covariances. These updates constrain drift between successful registrations.
On the hard subset of GeoVINS-TD,
distillation raised MINIMA-LightGlue's 20-m localization success
rate from 22.6\% to 82.4\%.
Compared with GeoVINS, EdgeVPS reduced median backend time per call by 51.1\%
and mean per-sequence 3-D position root-mean-square error
by 20.0\% on GeoVINS-TD and 55.8\% on MUN-FRL.
The compact map reduced peak resident memory by 58.3\%.
On an RK3588 rated at 6 trillion operations per second, EdgeVPS delivers 10-Hz estimates with asynchronous
1-Hz registration requests. In a flight replay, map updates began about 20~m above takeoff. After one position and heading fix, the flight controller
used EdgeVPS from takeoff to landing without switching to GNSS.

\end{abstract}

\begin{IEEEkeywords}
Aerial systems: perception and autonomy, localization, sensor fusion, visual--inertial navigation.
\end{IEEEkeywords}

\section{Introduction}
\label{sec:introduction}

\begin{figure}[!t]
\centering
\includegraphics[width=\columnwidth]{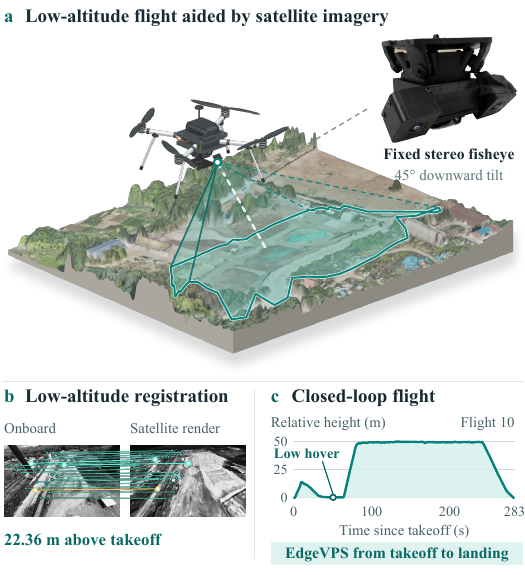}
\caption{EdgeVPS overview. (a) Illustrative camera footprint and mirrored
photo of the stereo fisheye pair. (b) A subset of the registration inliers at
22.36~m above takeoff in a separate offline replay. (c) Height relative to
the first plotted sample in Flight~10 (Fig.~\ref{fig:closed_loop_visual_gps}(c)).
The aircraft hovered near its initial height around 50~s before climbing
to 50~m. The flight controller used EdgeVPS position and velocity
estimates from takeoff to landing.}
\label{fig:opening_overview}
\end{figure}

Flight control requires continuous, low-latency state estimates~\cite{weiss2013mav}.
Without global navigation satellite system (GNSS) measurements,
visual--inertial odometry (VIO) provides these estimates~\cite{lin2018aerial},
but position and heading errors accumulate over time. Registering
onboard images to georeferenced satellite imagery can limit this
drift~\cite{geovins,ortholoc,lsvl}. GeoVINS~\cite{geovins} demonstrated
closed-loop flight using satellite imagery and VIO during cruise.
In both reported flights, however, the aircraft used GNSS for takeoff
and landing.

Extending map-aided navigation to takeoff and landing poses two
challenges on embedded platforms, where image registration and VIO
share limited processing power and memory.
First, a downward-facing camera covers little ground at low altitudes.
Tilting it forward extends coverage but increases the perspective
mismatch with orthorectified satellite imagery~\cite{ortholoc,anyvisloc}.
With limited overlap, sparse matchers may find too few correspondences.
Dense matching can improve localization at a higher computational
cost~\cite{anyvisloc}.
Second, flight control requires timely state estimates even when
registration is slow or fails. GeoVINS~\cite{geovins} uses later
observations of map features to limit drift between registrations.
Tracking these features separately adds computation, and jointly
estimating their positions enlarges the filter state.

The proposed Edge Visual Positioning System (EdgeVPS) uses a fixed
stereo fisheye pair tilted $45^\circ$ below the body horizontal
to capture the terrain ahead (Fig.~\ref{fig:opening_overview}).
As the camera footprint expands with altitude, full-resolution map
mosaics consume more memory. EdgeVPS therefore matches the map
resolution to the image scale and loads only the tiles needed to cover
the footprint. It rectifies the onboard image and renders the satellite
view from the estimated camera pose. To improve matching over weakly
textured terrain, we train \mbox{LightGlue}~\cite{lightglue} offline
with \mbox{MINIMA-RoMa}~\cite{minima,roma} as the dense teacher.
Predictions between \mbox{SuperPoint} keypoints~\cite{superpoint}
can supervise multiple candidates, giving more weight to closer ones.

VIO provides continuous estimates from takeoff, even before the
first successful registration. A verified homography assigns
map coordinates to existing VIO tracks without introducing a separate
map-feature tracker. The tracked features need not coincide with the keypoints
used for registration. Later observations of these tracks constrain
drift between registrations. EdgeVPS stores map points and their
marginal covariances outside the active filter state. Once a point
contributes to an update, its error can become correlated with the
navigation error.
Covariance~intersection~(CI)~\cite{ci_original} accounts for this
unknown correlation in later updates without explicitly maintaining
state--landmark cross-covariances.

The main contributions are as follows.
\begin{enumerate}
\item Our novel dense-to-sparse distillation method converts continuous
MINIMA-RoMa predictions into quality-weighted soft assignments over
discrete SuperPoint keypoints. This significantly improves matching in weakly
textured scenes without dense inference onboard. On GeoVINS-TD images that standard
LightGlue failed to localize within 20~m, MINIMA-LightGlue's
success rate at the same threshold rose from 22.6\% to 82.4\%
after distillation. We will
open-source the training code for the student network.

\item EdgeVPS uses a verified homography to assign map coordinates
to features already tracked by VIO, avoiding a separate map-feature
tracker. Map points remain outside the active filter state.
CI fuses subsequent observations without maintaining explicit
cross-covariances between the state and the map points.
EdgeVPS reduced median backend time per call by 51.1\% compared with GeoVINS.

\item EdgeVPS renders oblique satellite views by selecting map tiles
according to image scale and camera footprint. In a 38-frame replay,
the compact multiresolution map reduced peak resident memory by
58.3\% relative to the original map. On an RK3588~\cite{rockchip_rk3588}
rated at 6 trillion operations per second (TOPS) with 8-bit
integer precision (INT8), EdgeVPS delivers 10-Hz state estimates and
requests registration at 1~Hz. The flight controller used these
estimates from takeoff to landing.
\end{enumerate}

Sections~\ref{sec:related_work} and~\ref{sec:method} review related work
and describe the proposed system. Sections~\ref{sec:experiments}
and~\ref{sec:onboard} report benchmark and closed-loop flight results. Section~\ref{sec:conclusion} concludes the paper.
Appendix~\ref{app:settings} lists training and implementation details.

\section{Related Work}
\label{sec:related_work}

\subsection{Aerial Visual Geolocalization with Georeferenced Imagery}

Aerial visual geolocalization estimates position or pose by registering
onboard images to georeferenced imagery. On large maps, retrieval
narrows the search to candidate
regions~\cite{anyvisloc,he_map_alignment}. Registration criteria
include edge overlap~\cite{conte_aerial}, normalized
cross-correlation~\cite{lee_mountain}, and mutual
information~\cite{patel_ge}. Learned image transforms can improve
correlation across seasons~\cite{fragoso_vtrn}. For locally planar
terrain, a homography relates the two views~\cite{sthn,uasthn,airlock}.
With elevation data, matched map pixels can be lifted to 3-D for
perspective-$n$-point (PnP) pose estimation~\cite{ortholoc,anyvisloc,deco}.

OrthoTrack~\cite{orthotrack} propagates these correspondences by
optical flow and solves PnP between keyframe registrations.
These correspondences can also constrain a visual--inertial
estimator directly. Chiu et al.~\cite{chiu_georeg} combine
georeferenced feature tracks and inertial measurements in a
factor graph. GeoVINS~\cite{geovins} tightly couples inertial
measurements with landmark reprojection errors and satellite-derived
position constraints on the same landmarks.

Previous studies on aerial visual localization have largely focused
on nadir views~\cite{geovins,anyvisloc,patel_ge,chiu_georeg}.
However, for takeoff and landing, a nadir-facing camera may cover
too little ground, so that not enough image features can be obtained
for reliable registration.
EdgeVPS employs a forward-tilted stereo fisheye pair to extend
ground coverage and renders satellite imagery from the estimated
camera pose to mitigate the resulting perspective mismatch
before feature matching.

\subsection{Learned Cross-View Correspondence}

Even after viewpoint compensation, changes in illumination
and surface appearance can make the same ground feature
hard to identify in both images.
SuperPoint~\cite{superpoint}, XFeat~\cite{xfeat}, and
DeDoDe~\cite{dedode} extract local features. LightGlue~\cite{lightglue}
and SuperGlue~\cite{superglue} efficiently match sparse keypoints,
but weak texture can leave few repeatable detections.
Semi-dense matchers such as Efficient LoFTR~\cite{eloftr} and
CasP~\cite{casp} search a coarse grid and refine selected
matches, while DKM~\cite{dkm}
and RoMa~\cite{roma} estimate dense correspondence fields.
In semi-dense matching, the coarse grid reduces reliance on
repeatable keypoints in both images, and selective refinement
limits the number of fine-scale comparisons.
Denser matching can improve localization accuracy but
increase latency~\cite{ortholoc,anyvisloc}. On
\mbox{AnyVisLoc}~\cite{anyvisloc}, SuperPoint with GIM-LightGlue,
GIM-LoFTR, and RoMa localized 55.8\%, 59.5\%, and 70.1\% of
queries within 5~m using the top-ranked reference image.
Their respective runtimes were 75, 165, and 659~ms per frame.
In this comparison, RoMa gained 14.3 percentage points over
the sparse baseline but took 8.8 times as long per frame.

This trade-off motivates training sparse matchers with dense
correspondences. GIM~\cite{gim} propagates matches across video
frames and samples descriptors at the resulting coordinates to
train LightGlue~\cite{gim_lg_code}.
These training correspondences can come from a dense
matcher such as GIM-DKM~\cite{gim_lg_code}. MINIMA~\cite{minima} transfers
correspondence labels to synthetic cross-modal pairs. These labels
specify a target location but leave open how to distribute
supervision among nearby detections.
For example, if a prediction lies midway between two keypoints,
a small shift can switch the nearest neighbor even though
both candidates remain plausible.
In EdgeVPS, a frozen SuperPoint detector defines the candidates
for LightGlue. Distillation then gives greater weight to candidates
closer to each reliable MINIMA-RoMa prediction, even when it falls
between keypoints. In such a case, soft assignments preserve multiple
plausible matches without dense inference onboard.
Over weakly textured terrain, the distilled matcher can
supply enough inliers for pose estimation even when matches
from standard LightGlue fail geometric verification.

\subsection{Onboard Map-Aided Visual--Inertial Estimation}

A successful registration can provide a position estimate
for one frame or tie individual features to the map across
multiple frames.
Xing et al.~\cite{xing_dual_vision} and Lee et al.~\cite{lee_mountain}
use image-derived positions in extended Kalman filter (EKF)
updates. Mao et al.~\cite{mao_map} register 3-D points from VIO
to a 2-D map and fuse the resulting positions in a pose graph.
Hao et al.~\cite{hao_rvio} weight satellite-derived positions
by registration quality when fusing them with range--visual--inertial
odometry. These position constraints do not link later observations
of individual features to the map.
For example, a corner tracked across subsequent frames still
constrains relative motion, but the position measurement
alone does not specify the map coordinates of that corner.

\begin{figure*}[!t]
\centering
\includegraphics[width=\textwidth]{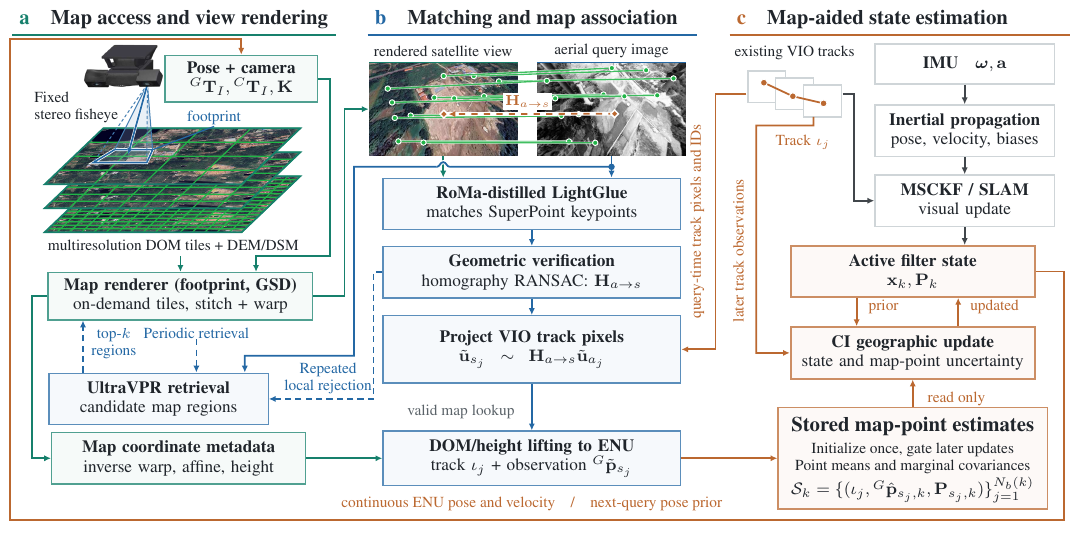}
\caption{Online EdgeVPS framework. (a) The estimated pose guides satellite-view rendering. Periodically or after repeated local failures, UltraVPR~\cite{ultravpr} proposes alternative regions. (b) Green lines show a subset of the inliers used to estimate $\mathbf H_{a\to s}$. The orange diamonds show a VIO pixel and its projection by the same homography as in Fig.~\ref{fig:method_satellite_view_generation}(d,e). (c) Later observations of this track constrain the navigation state through CI. The camera, footprint, and track are schematic.}
\label{fig:method_system_overview}
\end{figure*}

Feature-level fusion can preserve this link across frames.
The onboard cost of reusing these associations depends on how
features are tracked and how the estimator represents map-point
uncertainty.
Chiu et al.~\cite{chiu_georeg} combine georeferenced tracks with
inertial factors. GeoVINS~\cite{geovins} tracks map features
separately from VIO features.
Each subsequent observation of a mapped landmark can then
constrain the pose through its reprojection error, even
between successful registrations~\cite{geovins}.
Using a landmark in a filter update can correlate its position
error with the navigation error. Treating the two errors as
independent in later updates can make the filter
overconfident~\cite{schmidt,map_vil_numerical}.
The state--landmark cross-covariance records this dependence. Jointly estimating map points
enlarges the active state. Schmidt filters reduce computation by
holding map estimates fixed~\cite{schmidt,map_vil_numerical}.
DuToit et al.~\cite{dutoit_cskf}
factorize state--map cross-covariances, and Zhang et al.~\cite{zhang_map}
treat uncertain map keyframe poses as Schmidt states. In both cases, the cost
of storing and updating state--map correlations grows with
the number of map variables.

EdgeVPS uses a verified homography to georeference existing VIO
tracks without a separate map-feature tracker.
Even if the registration keypoints leave the field of view,
EdgeVPS can still use new pixel observations of active
map-associated tracks. It stores map points and their
marginal covariances outside the active state. CI~\cite{ci_original,ci_slam}
fuses these observations to limit drift between registrations
without explicitly maintaining state--map cross-covariances.

\section{Method}
\label{sec:method}

\subsection{Objective and System Overview}
\label{subsec:system_overview}

Given an initial geographic position and heading
(Sec.~\ref{subsec:closed_loop_visual_gps}),
EdgeVPS estimates a continuous trajectory from images, inertial measurements,
and a georeferenced map. Offline preparation tiles the digital orthophoto
map (DOM) at multiple resolutions, indexes regions for retrieval, and
distills a sparse matcher (Sec.~\ref{subsec:lightweight_matching}).
At runtime (Fig.~\ref{fig:method_system_overview}), the estimated camera
pose guides satellite-view rendering (Sec.~\ref{subsec:hierarchical_map}).
A verified registration assigns map coordinates to eligible VIO tracks.
CI updates fuse later observations of these tracks using map points
stored outside the active state (Sec.~\ref{subsec:ci_satellite_feature}).

\subsection{Problem Formulation}
\label{subsec:problem_formulation}

Let $\{G\}$ be the local east--north--up (ENU) frame defined by the WGS-84
reference $(\varphi_0,\lambda_0,h_0)$. Both the estimator and the geographic
map points are expressed in this frame. The inertial measurement unit
(IMU) and camera frames are $\{I\}$ and $\{C\}$, and
${}^{A}\mathbf T_B$ transforms points from $\{B\}$ to $\{A\}$.
Following OpenVINS~\cite{openvins}, the active filter state contains the
current IMU state $\mathbf x_{I_k}$, a window of historical IMU pose clones
$\mathbf x_H$, and conventional simultaneous localization and mapping
(SLAM) landmarks $\mathbf x_L$:
\begin{equation}
\mathbf{x}_k =
\left[
\mathbf{x}_{I_k}^{\top},
\mathbf{x}_{H}^{\top},
\mathbf{x}_{L}^{\top}
\right]^{\top}.
\label{eq:active_state}
\end{equation}
The current IMU state is
\begin{equation}
\mathbf x_{I_k} =
\left[
{}^{I_k}\bar q_G^\top,\,
{}^{G}\mathbf p_{I_k}^\top,\,
{}^{G}\mathbf v_{I_k}^\top,\,
\mathbf b_{g,k}^\top,\,
\mathbf b_{a,k}^\top
\right]^\top,
\label{eq:imu_state}
\end{equation}
where ${}^{I_k}\bar q_G$ represents the rotation from $\{G\}$ to
$\{I_k\}$. Following the Jet Propulsion Laboratory (JPL) convention
used in OpenVINS~\cite{openvins}, we write the vector part of the unit
quaternion first and the scalar part last. The position ${}^{G}\mathbf p_{I_k}$
and velocity ${}^{G}\mathbf v_{I_k}$ are expressed in $\{G\}$, and $\mathbf b_{g,k}$ and
$\mathbf b_{a,k}$ are the gyroscope and accelerometer biases. Let $n_h$ denote the
number of IMU pose clones in the sliding window and $n_l$ the number of active SLAM
landmarks. Their state blocks are
\begin{equation}
\begin{aligned}
\mathbf x_H &=
\left[{}^{I_1}\bar q_G^\top,{}^{G}\mathbf p_{I_1}^\top,\ldots,
{}^{I_{n_h}}\bar q_G^\top,{}^{G}\mathbf p_{I_{n_h}}^\top\right]^\top,\\
\mathbf x_L &=
\left[{}^{G}\mathbf p_1^\top,\ldots,
{}^{G}\mathbf p_{n_l}^\top\right]^\top.
\end{aligned}
\label{eq:window_landmark_state}
\end{equation}
Each clone retains only the IMU orientation and position at its image time.
Here ${}^{G}\mathbf p_j$ is the position of the $j$th active SLAM landmark.
Camera intrinsics and camera--IMU extrinsics remain fixed at their calibrated values.
The error state $\delta\mathbf x_k$ has dimension $15+6n_h+3n_l$
and covariance $\mathbf P_k$. In
$\mathbf x_k^{\mathrm{true}}=\mathbf x_k\boxplus\delta\mathbf x_k$,
each Euclidean error is the true value minus its current estimate.
For each rotation, $\boxplus$ converts the three-dimensional error
$\delta\boldsymbol\theta$ to the unit quaternion
$\operatorname{normalize}([\tfrac12\delta\boldsymbol\theta^\top,1]^\top)$
and left-multiplies the estimated quaternion by this increment~\cite{openvins}.
We propagate the IMU state between images and add a
clone of its pose at each processed image time. The same frontend
provides tracks for two types of local visual update. The multi-state
constraint Kalman filter (MSCKF) eliminates the triangulated point's
position error by nullspace projection~\cite{msckf}. A SLAM update
retains the landmark in $\mathbf x_L$ and estimates its position
jointly with the navigation state~\cite{openvins}.

After a geometrically verified image-to-map match, the estimated warp maps
the query-time observation of an existing VIO track $j$ into the rendered
satellite view. A valid map lookup then yields a three-dimensional geographic
observation ${}^{G}\tilde{\mathbf p}_{s_j}\in\mathbb R^3$ in the ENU frame.
The subscript $s$ denotes a satellite-map-derived point, and the tilde
distinguishes an observation from a state estimate. The georeferenced orthophoto
provides horizontal coordinates. The estimator samples the digital elevation model
(DEM) or digital surface model (DSM) at those coordinates to obtain the height.

For each georeferenced track the estimator stores the map-point estimate outside the
active state. The set of estimates at time $k$ is
\begin{equation}
\mathcal{S}_k =
\left\{
\left(
\iota_j,{}^{G}\hat{\mathbf p}_{s_j,k},\mathbf P_{s_j,k}
\right)
\right\}_{j=1}^{N_b(k)},
\label{eq:detached_bank}
\end{equation}
where $N_b(k)$ is the number of stored map points at time $k$.
The VIO track identifier $\iota_j$ persists across frames.
Verified registrations initialize or refresh the point mean
${}^{G}\hat{\mathbf p}_{s_j,k}\in\mathbb R^3$ and its marginal
covariance $\mathbf P_{s_j,k}\in\mathbb R^{3\times3}$.
We omit the time index on these quantities and the point count
when the update time is clear.

\subsection{Quality-Aware Dense-to-Sparse Assignment Distillation}
\label{subsec:lightweight_matching}

To improve registration while retaining sparse inference, LightGlue~\cite{lightglue}
is fine-tuned offline using predictions from a frozen MINIMA-RoMa
teacher~\cite{minima,roma}. For each aerial keypoint, the teacher predicts
a continuous location in the satellite image. The student scores the
detected satellite keypoints and an unmatched bin representing the
absence of a match. A reliable prediction yields a soft target if at
least one detection lies within the search radius. At runtime, the resulting RoMa-distilled
LightGlue matches SuperPoint~\cite{superpoint} keypoints between the aerial query and
the rendered satellite view. Random sample consensus (RANSAC) fits a
homography to verify the matches before geographic association.

\begin{figure*}[t]
\centering
\includegraphics[width=\textwidth]{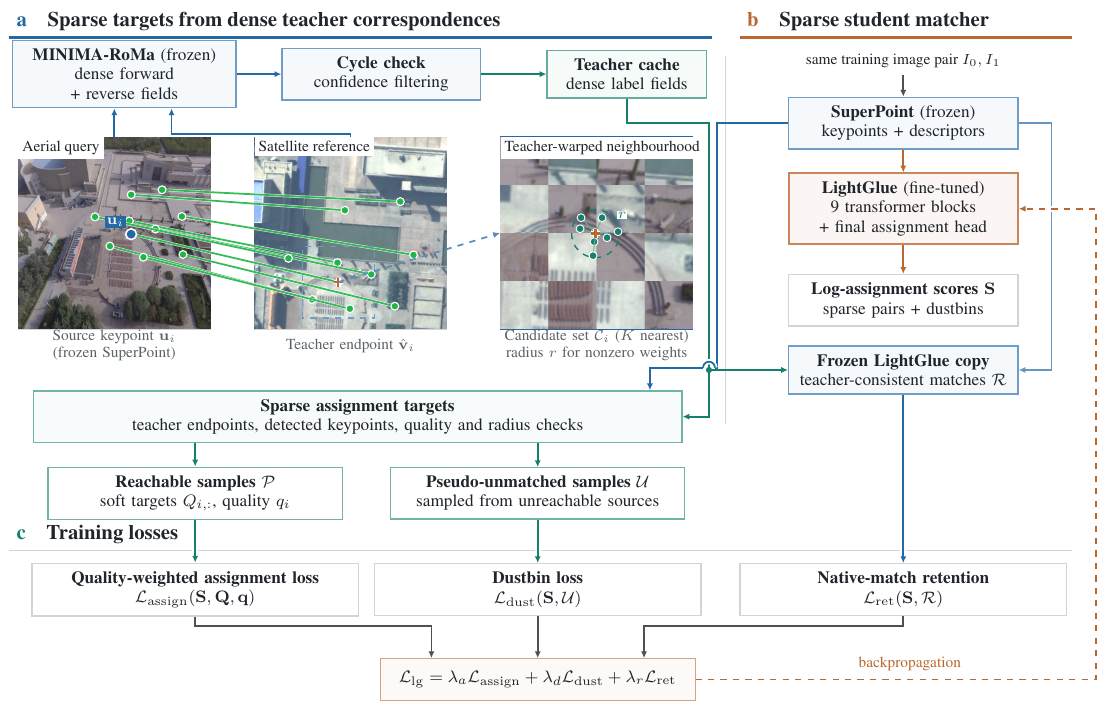}
\caption{Dense-to-sparse training on an aerial--satellite pair from AnyVisLoc~\cite{anyvisloc}.
(a) Green point pairs and lines show cycle-checked MINIMA-RoMa $T_{01}$
correspondences. The checkerboard alternates satellite pixels
and aerial pixels
sampled through $T_{10}$ beneath the measured endpoint and keypoints.
(b) The student predicts sparse assignments. A frozen copy of the
pretrained LightGlue model supplies the matches to retain.
(c) Three losses supervise
assignment, pseudo-unmatched rejection, and native-match retention.}
\label{fig:method_roma_distillation}
\end{figure*}

For a training pair $(I_0,I_1)$, frozen SuperPoint detects $M$ aerial keypoints and $N$
satellite keypoints. The two sets are denoted by
$\mathcal{K}_0=\{(\mathbf{u}_i,\mathbf{d}_i)\}_{i=1}^{M}$ and
$\mathcal{K}_1=\{(\mathbf{v}_j,\mathbf{e}_j)\}_{j=1}^{N}$, where $\mathbf u_i$ and
$\mathbf v_j$ are positions in the resized training images and $\mathbf d_i$ and
$\mathbf e_j$ are their descriptors. Let $\mathcal D_0$ and $\mathcal D_1$ map original
aerial and satellite coordinates to the corresponding resized coordinates.
Figure~\ref{fig:method_roma_distillation}(a) shows how the teacher endpoints and
detected keypoints yield sparse targets.

The teacher's forward field $T_{01}$ maps each original aerial-image position to a
continuous endpoint in the original satellite image. The reverse field $T_{10}$ maps
satellite positions back to aerial coordinates. Sampling $T_{01}$ at source keypoint
$\mathcal D_0^{-1}(\mathbf u_i)$ and converting its endpoint to resized satellite
coordinates gives $\hat{\mathbf v}_i=\mathcal D_1(T_{01}(\mathcal D_0^{-1}(\mathbf
u_i)))$.
We also assess the reliability of each correspondence using the forward and reverse
confidence values and the round-trip error at the original aerial-image resolution. For a continuous aerial position $\mathbf u$, let
$c_{01}$ be the forward confidence at $\mathbf u$ and $c_{10}$ the reverse confidence at
$T_{01}(\mathbf u)$. With cycle-consistency scale $r_c$ and
$\operatorname{clip}(z,a,b)=\min(\max(z,a),b)$, the round-trip error and quality field
are
\begin{align}
e_{\mathrm{cyc}}(\mathbf{u})
&=\left\|T_{10}(T_{01}(\mathbf{u}))-\mathbf{u}\right\|_2,\\
q(\mathbf{u})
&=\operatorname{clip}\!\left(
\sqrt{c_{01}c_{10}}
\exp\!\left[-\frac{e_{\mathrm{cyc}}(\mathbf{u})^2}{2r_c^2}\right],
0.02,1\right).
\label{eq:roma_teacher_quality}
\end{align}
We accept a teacher label only when both fields return finite endpoints inside their
respective destination images, both confidence values are finite and nonnegative, and
$e_{\mathrm{cyc}}\le r_c$. We cache the endpoint, quality, and validity fields offline.
For keypoint $\mathbf u_i$, bilinear interpolation gives the quality
$q_i=\operatorname{Bilinear}(q,\mathcal D_0^{-1}(\mathbf u_i))$.
We sample the validity mask at the nearest pixel. The cycle threshold
$r_c$ is measured in original aerial-image pixels.

For source $i$, $\mathcal C_i$ contains the indices of the $K$ detected satellite
keypoints nearest to $\hat{\mathbf v}_i$, independently of the initial matcher's
assignments. Let $\delta_{ij}=\|\mathbf{v}_j-\hat{\mathbf{v}}_i\|_2$
be the distance from candidate $j$ to the predicted endpoint.
The search radius $r$ and Gaussian width $\sigma$ are in resized
satellite-image pixels. Source $i$ is reachable if its
label is valid, $q_i\ge q_{\min}$, and at least one candidate satisfies
$\delta_{ij}\le r$. For a reachable source, the spatial weights and
normalized targets are given by
\begin{align}
w_{ij} &=
\exp\left(-\frac{\delta_{ij}^{2}}{2\sigma^2}\right)
\mathbb{I}\!\left[\delta_{ij}\le r\right],\\
Q_{ij} &=
\frac{w_{ij}}{\sum_{\ell\in\mathcal{C}_i}w_{i\ell}},
\quad j\in\mathcal{C}_i .
\label{eq:roma_soft_label}
\end{align}
Here $\mathbb{I}[\cdot]$ is the indicator function. Each reachable source
has at least one positive weight, so $\sum_{j\in\mathcal C_i} Q_{ij}=1$.
The quality $q_i$ controls source sampling and loss weighting.
For each training pair, we draw up to $B_P$ reachable sources without replacement
with weights $q_i$ to form $\mathcal P$ and sample up to $B_U$ unreachable
sources uniformly to form $\mathcal U$. These pseudo-unmatched labels reflect teacher
reliability and detector coverage. Reachable sources omitted by the $B_P$ budget are
excluded from both sets. Pairs without sampled positives are excluded from the batch mean.
An entirely empty batch contributes zero loss.

Given the same image pair, the student initialized from a pretrained LightGlue
checkpoint predicts the native log-assignment scores $\mathbf S$ in
Fig.~\ref{fig:method_roma_distillation}(b). Each $S_{ij}$ scores the assignment between
keypoint $i$ in the aerial image and keypoint $j$ in the satellite image. The last column scores unmatched aerial
keypoints and the last row scores unmatched satellite keypoints, giving
\begin{equation}
\mathbf{S}\in\mathbb{R}^{(M+1)\times(N+1)}.
\end{equation}
Only candidates within $r$ of the endpoint receive positive target mass. The losses in
Fig.~\ref{fig:method_roma_distillation}(c) use these native scores without further row
normalization. The
quality-weighted assignment loss is
\begin{equation}
\mathcal{L}_{\mathrm{assign}} =
-
\frac{
\sum_{i\in\mathcal{P}}
q_i\sum_{j\in\mathcal{C}_i} Q_{ij} S_{ij}
}{
\sum_{i\in\mathcal{P}} q_i
}.
\label{eq:roma_assignment_loss}
\end{equation}
For a pseudo-unmatched source $i\in\mathcal{U}$, $S_{i,\varnothing}$ is the
student's native log score for the unmatched bin. The dustbin
loss encourages rejection under the training gates:
\begin{equation}
\mathcal{L}_{\mathrm{dust}} =
-
\frac{1}{|\mathcal{U}|}
\sum_{i\in\mathcal{U}} S_{i,\varnothing}.
\end{equation}
The frozen copy of LightGlue provides pairs to retain during fine-tuning.
Its set $\mathcal R$ includes pairs for which the teacher label passes the validity and quality
gates and the predicted target keypoint lies within $r_{\mathrm{ret}}=8$ pixels of the teacher
endpoint in the resized satellite image. We encourage the student to preserve these assignments with the native-match
retention loss
\begin{equation}
\mathcal{L}_{\mathrm{ret}} =
-
\frac{1}{|\mathcal{R}|}
\sum_{(i,j)\in\mathcal{R}} S_{ij}.
\end{equation}
The dustbin or retention term is zero when its sample set is empty. Together the losses
transfer teacher assignments, encourage rejection of pseudo-unmatched sources, and
preserve teacher-consistent native assignments. With respective weights $\lambda_a$,
$\lambda_d$, and $\lambda_r$, the total loss is
\begin{equation}
\mathcal{L}_{\mathrm{lg}} =
\lambda_a\mathcal{L}_{\mathrm{assign}}
+
\lambda_d\mathcal{L}_{\mathrm{dust}}
+
\lambda_r\mathcal{L}_{\mathrm{ret}} .
\label{eq:roma_lg_loss}
\end{equation}
We fine-tune LightGlue's nine transformer blocks and final assignment head using
normalized keypoints and 256-D descriptors. SuperPoint remains frozen.
Appendix~\ref{app:settings} lists the training settings and loss weights. At runtime
the distilled matcher retains the native sparse inputs, outputs, and inference
architecture. The dense teacher and target construction are used only during training.

\subsection{Hierarchical Map Access and View Generation}
\label{subsec:hierarchical_map}

\begin{figure*}[!t]
\centering
\includegraphics[width=\textwidth]{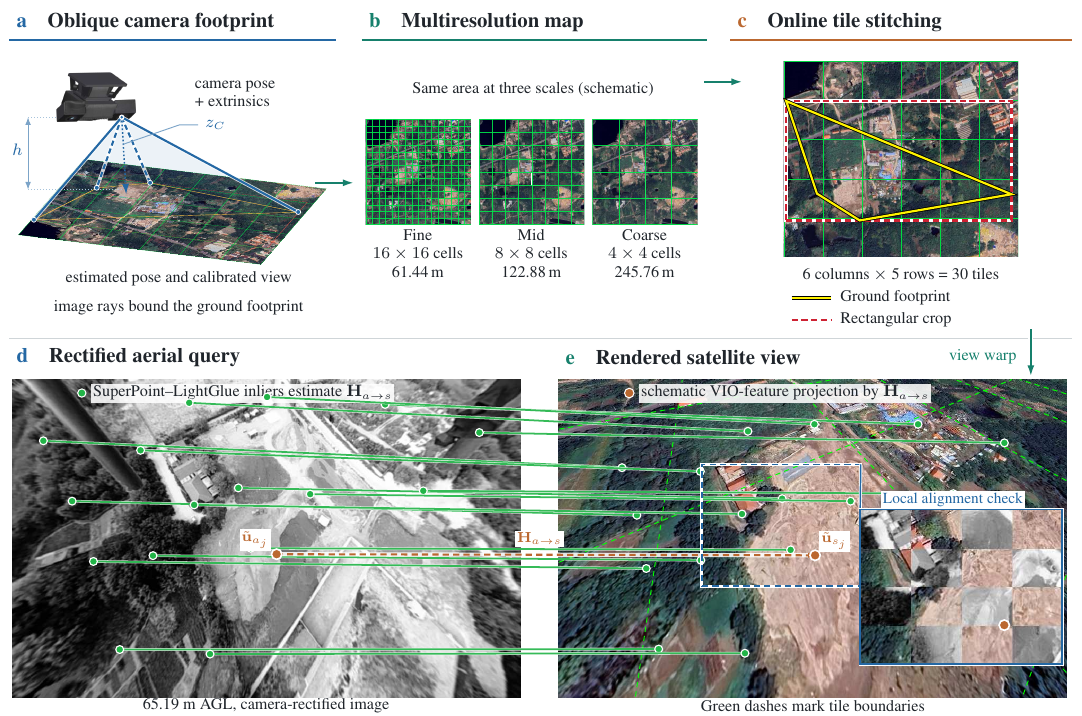}
\caption{From camera footprint to map association. (a) The camera pose and calibration determine the footprint. (b) The grids illustrate how tile width on the ground changes with resolution. (c) For this query, the renderer stitches 30 tiles and crops the mosaic to the rectangle enclosing the footprint. (d,e) Green matches estimate $\mathbf H_{a\to s}$ between the rectified query and the rendered view. The orange dots illustrate the projection of a VIO pixel. Green dashes mark tile boundaries. The enlarged checkerboard alternates satellite patches with warped aerial patches to show local alignment.}
\label{fig:method_satellite_view_generation}
\end{figure*}

The sparse matcher requires a satellite view of the area observed in the
aerial query. The map manager renders this view from the relevant tiles. The
estimated camera pose and calibrated view define a ground footprint using the
available DEM or DSM.
Rays from the camera center through the four rectified image corners
intersect the terrain model. The four intersections approximate the ground
footprint and define a homography that warps the orthophoto into the
camera view before feature matching (Fig.~\ref{fig:method_satellite_view_generation}).

\begingroup
\setlength{\parskip}{0pt}
To limit onboard image-memory use, the manager loads a map resolution suited
to the aerial query and assembles only the required tile range. The
georeferenced DOM is prepared as indexed, $512\times512$-pixel tiles at
multiple ground sampling distances (GSDs, in meters per pixel). Each tile has
the same pixel dimensions. Doubling the GSD doubles its ground width and
height. For footprint edge lengths $L_x,L_y$ and rectified query dimensions
$W_q,H_q$, the approximate query GSD is
\begin{equation}
\rho_q=\max\!\left(\frac{L_x}{W_q},\frac{L_y}{H_q}\right).
\label{eq:query_gsd}
\end{equation}
This scale changes with flight height and viewing geometry. Let $\rho_0$ be
the source DOM GSD, $s_\ell$ the source-pixel width covered by a level-$\ell$
tile, and $B=512$ its stored pixel width. The map GSD and initial level choice
are
\begingroup
\setlength{\abovedisplayskip}{6pt}
\setlength{\belowdisplayskip}{6pt}
\setlength{\abovedisplayshortskip}{6pt}
\setlength{\belowdisplayshortskip}{6pt}
\begin{equation}
\rho_\ell=\rho_0\frac{s_\ell}{B},\qquad
\ell^\star=\arg\min_\ell |\rho_\ell-\rho_q|.
\label{eq:map_level_selection}
\end{equation}
\endgroup
At level $\ell^\star$, the renderer estimates the mosaic size by
padding the footprint's bounding rectangle by one tile on each side.
If the estimated width or height exceeds 3000 pixels, the renderer
repeats the check at successively coarser levels until both dimensions
fit or the coarsest level is reached.
The renderer then stitches the selected tiles, crops the bounding
rectangle, and warps the crop to the query view. The inverse warp
and tile offsets preserve the mapping back to DOM coordinates.

Periodically or after repeated local registration failures,
UltraVPR~\cite{ultravpr} ranks geotagged tiles to propose regions
beyond the local search. Each tile center replaces the query latitude
and longitude while retaining the query attitude and altitude for
view generation. After sparse matching and RANSAC, the verified
candidate with the most inliers guides subsequent local queries.
Ties are broken by inlier ratio, then match count, then retrieval
similarity.
\par
\endgroup

\subsection{CI Updates from Map-Associated Tracks}
\label{subsec:ci_satellite_feature}

The satellite-matching thread of GeoVINS~\cite{geovins} tracks
SuperPoint features separately from VIO tracks. The filter jointly
estimates the geographic landmarks and the navigation state. In EdgeVPS, the matching thread
uses SuperPoint correspondences to estimate the homography
$\mathbf H_{a\to s}$ from the rectified aerial query to the rendered
satellite view. In Fig.~\ref{fig:method_satellite_view_generation}(d,e),
the green matches determine $\mathbf H_{a\to s}$, which also maps the
orange VIO pixel into the satellite view. This lets EdgeVPS associate
VIO tracks with the map independently of the registration keypoints.

In Algorithm~\ref{alg:online_satellite_estimation}, the matching thread
writes verified geographic observations to a shared buffer. Meanwhile,
the estimation thread tracks features, updates the navigation state,
and reads buffered results at each image time to refresh $\mathcal S_k$.
If registration fails, CI updates~\cite{ci_slam} can still use new
observations of previously associated tracks.

\begin{figure}[!t]
\refstepcounter{algorithm}
\label{alg:online_satellite_estimation}
\hrule
\smallskip
\noindent\textbf{Algorithm \thealgorithm}\quad Online satellite-aided state estimation
\smallskip
\hrule
\smallskip
\begin{algorithmic}[1]
\small
\Statex \textbf{Input:} IMU/images, calibration, DOM/DSM, retrieval index
\Statex \textbf{Maintain:} active state $(\mathbf x_k,\mathbf P_k)$, VIO tracks, stored map points $\mathcal S_k$, and a buffer for completed registrations
\Statex \textbf{Initialize:} Set $\mathcal S_0=\varnothing$ and clear the buffer
\Statex \textbf{Output:} updated navigation state and map-point estimates
\Statex \textbf{Asynchronous map-matching thread:}
\State \textbf{On query:} render a local or retrieved satellite view using the query pose (Sec.~\ref{subsec:hierarchical_map})
\State Match the image pair and verify $\mathbf H_{a\to s}$ (Sec.~\ref{subsec:lightweight_matching})
\State Project query-frame VIO pixels through $\mathbf H_{a\to s}$. Invert the rendering warp, look up map coordinates and height, and convert to ENU via \eqref{eq:geographic_point_observation}
\State Write verified pairs $\{(\iota_j,{}^G\tilde{\mathbf p}_{s_j})\}_j$, query time, and registration quality to the buffer
\Statex \textbf{Visual--inertial estimation thread:}
\State \textbf{On IMU input:} buffer measurements for propagation
\State \textbf{On image input:} track features, propagate and clone pose
\State Consume buffered results to initialize or refresh $\mathcal S_k$ for active tracks (Sec.~\ref{subsubsec:geographic_bank})
\State Set aside map-associated tracks and reserve eligible long tracks for map lookup. Use remaining eligible tracks for MSCKF and SLAM updates via \eqref{eq:eskf_innovation}--\eqref{eq:eskf_update}
\Statex \hspace{1em}Let $\mathcal A$ contain current observations accepted under Sec.~\ref{subsec:ci_satellite_feature}
\If{a CI update is scheduled and $\mathcal A\ne\varnothing$}
  \State Stack \eqref{eq:feature_pixel_residual} over accepted observations $\mathcal A$ at the latest clone into $\mathbf r_{\mathrm{sat}}$. Form $\mathbf H_x,\mathbf H_s,\mathbf P_s^{\rm mdl}$ via \eqref{eq:sat_linearized}--\eqref{eq:selected_bank_covariance}
  \State Set CI inputs via \eqref{eq:ci_effective_covariances} and apply the shared update \eqref{eq:eskf_innovation}--\eqref{eq:eskf_update}
\EndIf
\State If a query is due and the matcher is idle, submit the image, pose, and eligible track pixels and IDs
\State Drop map associations when tracks end or fail the pixel gate twice in a row. Update the clone window and publish the state
\end{algorithmic}
\smallskip
\hrule
\end{figure}

\subsubsection{Geographic Association and Map-Point Storage}
\label{subsubsec:geographic_bank}

The rendering warp uses the four terrain intersections to predict the
view before matching. RANSAC estimates $\mathbf H_{a\to s}$ from
LightGlue inliers to refine the alignment. Relief and occlusion can
leave local errors.
A geographic gate checks new positions for existing map points, and
a pixel gate checks their reprojections in later images.
Let $\tilde{\mathbf u}_{a_j}$ be the homogeneous pixel of VIO track $j$
at the query time, expressed in the same image coordinates used to
estimate $\mathbf H_{a\to s}$. The rendered-view coordinate is
$\tilde{\mathbf u}_{s_j}\sim\mathbf H_{a\to s}\tilde{\mathbf u}_{a_j}$
(Fig.~\ref{fig:method_satellite_view_generation}(d,e)). The track identifier
links the map point to later observations.

For each mapped feature observation, the inverse view warp and stitching metadata
recover DOM coordinates. The map affine transform gives Universal Transverse
Mercator (UTM) coordinates
$(e_s,n_s)$. These are converted to latitude/longitude $(\varphi_s,\lambda_s)$
and combined with DEM/DSM elevation. The geodetic-to-ENU conversion
$\operatorname{LocalCartesian}$ requires both the map height $h_s$ and
the origin height $h_0$ to be expressed as WGS-84 ellipsoidal heights:
\begin{equation}
{}^{G}\tilde{\mathbf{p}}_{s_j} =
\operatorname{LocalCartesian}_{(\varphi_0,\lambda_0,h_0)}
\left(\varphi_s,\lambda_s,h_s\right).
\label{eq:geographic_point_observation}
\end{equation}
Both the map point and the VIO poses are now expressed in the same ENU frame $\{G\}$.

These geographic observations initialize or refresh entries in $\mathcal S_k$
defined in~\eqref{eq:detached_bank}. Cross-covariances between the active
state and the stored points are not maintained.

The horizontal and vertical standard deviations $\sigma_h$ and
$\sigma_u$ define the observation covariance
$\boldsymbol{\Sigma}_s=\operatorname{diag}(\sigma_h^2,\sigma_h^2,\sigma_u^2)$.
To refresh an existing point, the estimator tests the squared normalized
innovation $d_j^2$ against a chi-square threshold with three degrees of freedom.
\begin{equation}
\begin{aligned}
\mathbf e_j &= {}^{G}\tilde{\mathbf{p}}_{s_j}
-{}^{G}\hat{\mathbf{p}}_{s_j},\\
d_j^2 &= \mathbf e_j^{\top}
\left(\mathbf{P}_{s_j}+\boldsymbol{\Sigma}_s\right)^{-1}\mathbf e_j.
\end{aligned}
\label{eq:bank_geographic_gate}
\end{equation}
New map observations are modeled as uncorrelated with the stored
estimate error, giving the innovation covariance in
\eqref{eq:bank_geographic_gate}. Accepted observations refresh the stored
estimate through a Kalman update.
Tracks already associated with the map are excluded from MSCKF and
SLAM updates. Before adding new SLAM landmarks to $\mathbf x_L$, the
estimator reserves eligible long-lived VIO tracks for map association.
When a registration returns, a reserved track must still be active
and have a valid map lookup for its query-frame observation.
If space is available, the estimator initializes its entry in
$\mathcal S_k$ with mean ${}^{G}\tilde{\mathbf{p}}_{s_j}$ and
covariance $\boldsymbol{\Sigma}_s$.

\subsubsection{Visual Residuals and Local Feature Updates}

All three update paths use the same image-projection model.
For feature $j$ observed at clone time $i$, let $\mathbf z_{ij}$ be its
measured image pixel and ${}^{G}\hat{\mathbf p}_j$ its position estimate.
This estimate comes from triangulation for an MSCKF track, from
$\mathbf x_L$ for a SLAM landmark, or from $\mathcal S_k$ for a
map-associated track. Each observation uses its calibrated
extrinsics $({}^{C}\mathbf R_I,{}^{C}\mathbf p_I)$ and projection $\pi$,
including distortion. The prediction and residual are
\begin{align}
{}^{I_i}\hat{\mathbf p}_j &=
{}^{I_i}\mathbf R_G({}^G\hat{\mathbf p}_j-{}^G\mathbf p_{I_i}),\notag\\
\hat{\mathbf z}_{ij} &=
\pi({}^{C}\mathbf R_I\,{}^{I_i}\hat{\mathbf p}_j+{}^{C}\mathbf p_I),
\label{eq:feature_projection}\\
\mathbf r_{ij}&=\mathbf z_{ij}-\hat{\mathbf z}_{ij}.
\label{eq:feature_pixel_residual}
\end{align}
The Jacobians below are derivatives of the observation model with respect
to the corresponding error coordinates. Pixel noise is modeled as
zero-mean Gaussian.

\emph{MSCKF tracks.} A triangulated feature is not included in the
active state. Following MSCKF~\cite{openvins,msckf}, stack its multi-view
residuals into $\mathbf r_j$. Let ${}^{G}\delta\mathbf p_j$ be its position
error, $\mathbf H_{x,j}$ and $\mathbf H_{f,j}$ the state and feature
Jacobians, and $\mathbf n_j\sim\mathcal N(\mathbf0,\boldsymbol{\Sigma}_j)$ the
stacked pixel noise. Choose an orthonormal left-nullspace basis
$\mathbf N_j$ such that $\mathbf N_j^\top\mathbf H_{f,j}=\mathbf0$.
Then
\begin{equation}
\begin{aligned}
\mathbf r_j&\simeq\mathbf H_{x,j}\delta\mathbf x_k
+\mathbf H_{f,j}{}^{G}\delta\mathbf p_j+\mathbf n_j,\\
\mathbf N_j^\top\mathbf r_j&\simeq
\mathbf N_j^\top\mathbf H_{x,j}\delta\mathbf x_k
+\mathbf N_j^\top\mathbf n_j.
\end{aligned}
\label{eq:msckf_nullspace}
\end{equation}
Stacking the projected residuals $\mathbf N_j^\top\mathbf r_j$ and
Jacobians $\mathbf N_j^\top\mathbf H_{x,j}$ gives $\mathbf r_m$, $\mathbf H_m$, and
noise $\mathbf n_m$ with covariance $\boldsymbol{\Sigma}_m$, assembled from
$\mathbf N_j^\top\boldsymbol{\Sigma}_j\mathbf N_j$.
\begin{equation}
\mathbf r_m\simeq\mathbf H_m\delta\mathbf x_k+\mathbf n_m.
\label{eq:msckf_linearized}
\end{equation}

\emph{In-state SLAM landmarks.} The landmark positions belong to
$\mathbf x_L$ in~\eqref{eq:active_state}. Their Jacobians are incorporated
into the corresponding columns of the active-state Jacobian, so the
navigation variables and landmarks are updated jointly~\cite{openvins}.
Denote the stacked residual, full-state Jacobian, and pixel noise by
$\mathbf r_l$, $\mathbf H_l$, and
$\mathbf n_l\sim\mathcal N(\mathbf0,\boldsymbol{\Sigma}_l)$, respectively.
The linearized SLAM residual is
\begin{equation}
\mathbf r_l\simeq\mathbf H_l\delta\mathbf x_k+\mathbf n_l.
\label{eq:slam_linearized}
\end{equation}

The filter applies the same error-state update separately to the
accepted MSCKF and SLAM residuals. Let $-$ and $+$ denote the estimates immediately before and after each
update.
In~\eqref{eq:eskf_innovation}--\eqref{eq:eskf_update}, $\mathbf r$,
$\mathbf H$, and $\bar{\boldsymbol{\Sigma}}$ denote the stacked residual,
the observation Jacobian with respect to $\delta\mathbf x_k$, and the
effective noise covariance, respectively.
For the MSCKF update based on~\eqref{eq:msckf_linearized}, set
$\mathbf r=\mathbf r_m$, $\mathbf H=\mathbf H_m$, and
$\bar{\boldsymbol{\Sigma}}=\boldsymbol{\Sigma}_m$.
For the SLAM update based on~\eqref{eq:slam_linearized}, set
$\mathbf r=\mathbf r_l$, $\mathbf H=\mathbf H_l$, and
$\bar{\boldsymbol{\Sigma}}=\boldsymbol{\Sigma}_l$.
Both updates use the prior state covariance
$\bar{\mathbf P}_k^-=\mathbf P_k^-$.
The error-state update is~\cite{manifold_boxplus}
\begin{align}
\mathbf S&=\mathbf H\bar{\mathbf P}_k^-\mathbf H^\top+\bar{\boldsymbol{\Sigma}},
\label{eq:eskf_innovation}\\
\mathbf K&=\bar{\mathbf P}_k^-\mathbf H^\top\mathbf S^{-1},
\label{eq:eskf_gain}\\
\mathbf x_k^+&=\mathbf x_k^-\boxplus\mathbf K\mathbf r,\\
\mathbf P_k^+&=\bar{\mathbf P}_k^- -\mathbf K\mathbf S\mathbf K^\top.
\label{eq:eskf_update}
\end{align}
\subsubsection{Map-Associated Track Residuals and CI Update}

At the latest clone, the pixel gate checks each map-associated track's
reprojection residual against its predicted uncertainty. Two consecutive
pixel-gate failures remove the track's map association. After a prolonged gap in CI updates, a recent
registration with strong geometric support can temporarily bypass this
gate (Appendix~\ref{app:settings}). The stored means and covariances
remain fixed during the navigation update.

Let $\mathcal A$ contain the accepted observations in
Algorithm~\ref{alg:online_satellite_estimation}. Stack their residuals
from~\eqref{eq:feature_pixel_residual} into $\mathbf r_{\mathrm{sat}}$.
Let $\mathbf H_x$ be the corresponding active-state Jacobian and $\mathbf H_s$ their
Jacobian with respect to the stored map-point positions. The unknown
position error ${}^{G}\delta\mathbf p_s$ is the difference between the
true positions and the stored means. With pixel noise
$\mathbf n_{\mathrm{pix}}\sim\mathcal N(\mathbf0,\boldsymbol{\Sigma}_{\mathrm{pix}})$,
the linearized residual is
\begin{equation}
\mathbf r_{\mathrm{sat}}\simeq\mathbf H_x\delta\mathbf x_k
+\mathbf H_s{}^{G}\delta\mathbf p_s
+\mathbf n_{\mathrm{pix}}.
\label{eq:sat_linearized}
\end{equation}
Only $\delta\mathbf x_k$ corrects the active state.
For the $N_p$ selected points, the map-error model neglects correlations
among points and uses the block-diagonal covariance
\begin{equation}
\mathbf P_s^{\rm mdl}=\operatorname{blkdiag}\left(
\mathbf P_{s_1},\ldots,\mathbf P_{s_{N_p}}\right).
\label{eq:selected_bank_covariance}
\end{equation}

Let $\mathbf C_{xs}$ denote the unknown cross-covariance between the active state and
stored map points. For this joint error model, covariance
intersection~\cite{ci_original} bounds the joint covariance without storing
$\mathbf C_{xs}$~\cite{ci_slam,distributed_cvio}:
\begin{equation}
\begin{bmatrix}
\mathbf P_k^- & \mathbf C_{xs}\\
\mathbf C_{xs}^{\top} & \mathbf P_s^{\rm mdl}
\end{bmatrix}
\preceq
\begin{bmatrix}
\mathbf P_k^-/\omega_x & \mathbf 0\\
\mathbf 0 & \mathbf P_s^{\rm mdl}/\omega_s
\end{bmatrix},
\label{eq:ci_joint_bound}
\end{equation}
where $\omega_x>0$, $\omega_s>0$, and $\omega_x+\omega_s=1$.
The block-diagonal approximation does not in general bound shared map
errors. With pixel noise modeled as uncorrelated with the state and
map-point errors, the update uses
\begin{equation}
\bar{\mathbf P}_k^-=\frac{\mathbf P_k^-}{\omega_x},\qquad
\bar{\boldsymbol{\Sigma}}=\boldsymbol{\Sigma}_{\mathrm{pix}}
+\frac{\mathbf H_s\mathbf P_s^{\rm mdl}\mathbf H_s^\top}{\omega_s}.
\label{eq:ci_effective_covariances}
\end{equation}
The second term in $\bar{\boldsymbol{\Sigma}}$ accounts for projected map-point
uncertainty. For the CI update, we substitute $\mathbf r=\mathbf r_{\mathrm{sat}}$
and $\mathbf H=\mathbf H_x$ from~\eqref{eq:sat_linearized} together with
the covariances in~\eqref{eq:ci_effective_covariances} into
\eqref{eq:eskf_innovation}--\eqref{eq:eskf_update}.

Jointly estimating $N_b$ map points would add $3N_b$ state variables.
EdgeVPS stores one mean and one $3\times3$ marginal covariance per
point outside the state. Storage grows linearly with $N_b$. The cost
of a CI update still depends on the number $N_p$ of selected points.

\section{Experiments}
\label{sec:experiments}

This section evaluates the performance of the proposed system in terms of
single-frame localization, trajectory accuracy, computational cost,
and registration during takeoff.

\subsection{Experimental Setup}
\label{subsec:exp_setup}

Trajectory evaluation covers GeoVINS-TD (TD) sequences 01--11~\cite{geovins}, nine stereo
FGI-Masala (FGI) flights grouped by flight height (60, 80, and 100~m)~\cite{fgimasala}, and the downward-monocular MUN-FRL (MUN) Bell~412
Datasets~3--6~\cite{munfrl}.
Replay starts from the navigation poses supplied with each dataset.
On MUN, reference-position aiding for EdgeVPS and GeoVINS ends 20~s
after horizontal speed first reaches 3~m/s. Scoring starts at this cutoff.
For each trajectory computed here, we fit one 3-D translation and one yaw
rotation offline using time-paired estimated and reference positions
over the full evaluation interval. Scale remains fixed.
The TD11 trajectory evaluation uses the available 749.9-s interval.
Matcher-only evaluation also covers the complete official test sets:
1591 OrthoLoC pairs~\cite{ortholoc} and 1122 MovingDrone
keyframes from OrthoTrack~\cite{orthotrack}, spanning five in-place and five
out-of-place sequences.
The takeoff replay (Sec.~\ref{subsec:exp_map_access}) uses a recording
separate from the twelve closed-loop tests (Sec.~\ref{sec:onboard}).

For closed-loop flights with a single-point GNSS reference, we fit
one translation and yaw rotation per flight to positions recorded
while PX4 selected EdgeVPS. Only the rotation applies to velocity.
We report horizontal position and velocity root-mean-square errors
(RMSEs) over these intervals. For each flight, we also compute
the fraction of the recorded interval during which EdgeVPS provided
the navigation input to the flight controller.

MINIMA-RoMa supervises two LightGlue students. \mbox{R-LG} starts
from MINIMA-LightGlue (\mbox{M-LG})~\cite{minima} and \mbox{GR-LG}
from GIM-LightGlue (\mbox{GIM-LG})~\cite{gim}.
R-LG training uses 11,933 AnyVisLoc pairs~\cite{anyvisloc} disjoint
from the evaluation data.
Appendix~\ref{app:settings} lists the optimization and deployment settings.
Retrieval uses the released UltraVPR model.

\begin{table*}[t]
\centering
\caption{Matcher localization accuracy and latency.
R-LG and GR-LG are initialized from MINIMA-LightGlue and GIM-LightGlue,
respectively. Both are trained with MINIMA-RoMa supervision.}
\label{tab:matcher_pnp_ablation}
\footnotesize
\setlength{\tabcolsep}{2.7pt}
\renewcommand{\arraystretch}{1.03}
\begin{tabular*}{\textwidth}{@{\extracolsep{\fill}}lrcccccccc@{}}
\toprule
Data & Pairs & Threshold (m) & LG & M-LG & GIM-LG & \textbf{R-LG} & \textbf{GR-LG} & ELoFTR & M-RoMA \\
 & & & \multicolumn{7}{c}{PnP localization rate (\%)} \\
\midrule
\multicolumn{10}{l}{\textit{TD/FGI/MUN: up to 2000 sparse keypoints, FP16}} \\
\multicolumn{10}{l}{\textit{GeoVINS-TD}} \\
TD01 & 136 & 5/10/20 & 78.7/97.1/\textcolor{secondblue}{\bfseries 99.3} & 75.0/96.3/\textcolor{secondblue}{\bfseries 99.3} & 72.8/92.6/94.1 & 80.1/\textcolor{secondblue}{\bfseries 99.3}/\textcolor{bestgreen}{\bfseries 100.0} & \textcolor{secondblue}{\bfseries 83.1}/\textcolor{bestgreen}{\bfseries 100.0}/\textcolor{bestgreen}{\bfseries 100.0} & 73.5/90.4/94.1 & \textcolor{bestgreen}{\bfseries 92.6}/\textcolor{secondblue}{\bfseries 99.3}/\textcolor{bestgreen}{\bfseries 100.0} \\
TD02 & 165 & 5/10/20 & 60.6/78.2/84.8 & 59.4/79.4/86.1 & 64.2/78.8/81.8 & \textcolor{secondblue}{\bfseries 66.7}/\textcolor{bestgreen}{\bfseries 89.1}/\textcolor{bestgreen}{\bfseries 95.8} & 64.2/84.8/\textcolor{secondblue}{\bfseries 94.5} & 60.0/80.6/89.1 & \textcolor{bestgreen}{\bfseries 75.2}/\textcolor{secondblue}{\bfseries 86.7}/92.7 \\
TD03 & 239 & 5/10/20 & 70.3/89.1/95.8 & 72.8/88.3/95.4 & 71.1/90.0/93.7 & 76.6/\textcolor{secondblue}{\bfseries 95.8}/\textcolor{bestgreen}{\bfseries 100.0} & \textcolor{secondblue}{\bfseries 77.8}/\textcolor{bestgreen}{\bfseries 96.7}/\textcolor{secondblue}{\bfseries 99.6} & 70.7/93.7/95.4 & \textcolor{bestgreen}{\bfseries 82.0}/\textcolor{bestgreen}{\bfseries 96.7}/\textcolor{bestgreen}{\bfseries 100.0} \\
TD04 & 236 & 5/10/20 & 64.0/80.9/86.9 & 62.3/78.8/85.6 & 64.0/76.7/80.1 & 71.2/\textcolor{secondblue}{\bfseries 88.6}/\textcolor{bestgreen}{\bfseries 94.9} & \textcolor{secondblue}{\bfseries 72.0}/85.2/\textcolor{secondblue}{\bfseries 94.1} & 60.2/74.2/83.9 & \textcolor{bestgreen}{\bfseries 77.1}/\textcolor{bestgreen}{\bfseries 89.8}/\textcolor{bestgreen}{\bfseries 94.9} \\
TD05 & 322 & 5/10/20 & 10.2/51.6/79.8 & \textcolor{bestgreen}{\bfseries 13.4}/54.7/79.8 & 10.2/55.9/76.7 & 10.2/\textcolor{secondblue}{\bfseries 64.3}/\textcolor{secondblue}{\bfseries 94.7} & 11.5/59.0/89.4 & \textcolor{secondblue}{\bfseries 12.4}/55.9/84.2 & 10.2/\textcolor{bestgreen}{\bfseries 68.3}/\textcolor{bestgreen}{\bfseries 96.0} \\
TD06 & 115 & 5/10/20 & 61.7/82.6/91.3 & 63.5/80.9/89.6 & 57.4/79.1/84.3 & \textcolor{secondblue}{\bfseries 70.4}/\textcolor{bestgreen}{\bfseries 97.4}/\textcolor{secondblue}{\bfseries 99.1} & 63.5/85.2/\textcolor{bestgreen}{\bfseries 100.0} & 57.4/84.3/93.9 & \textcolor{bestgreen}{\bfseries 78.3}/\textcolor{secondblue}{\bfseries 93.0}/98.3 \\
TD07 & 132 & 5/10/20 & 62.9/89.4/\textcolor{secondblue}{\bfseries 99.2} & 65.9/89.4/\textcolor{secondblue}{\bfseries 99.2} & 65.9/89.4/95.5 & 66.7/\textcolor{bestgreen}{\bfseries 99.2}/\textcolor{bestgreen}{\bfseries 100.0} & \textcolor{bestgreen}{\bfseries 74.2}/\textcolor{secondblue}{\bfseries 97.0}/\textcolor{bestgreen}{\bfseries 100.0} & \textcolor{secondblue}{\bfseries 67.4}/91.7/\textcolor{secondblue}{\bfseries 99.2} & \textcolor{bestgreen}{\bfseries 74.2}/\textcolor{bestgreen}{\bfseries 99.2}/\textcolor{bestgreen}{\bfseries 100.0} \\
TD08 & 133 & 5/10/20 & 82.0/92.5/93.2 & 78.2/92.5/93.2 & 82.7/90.2/91.0 & \textcolor{secondblue}{\bfseries 86.5}/\textcolor{bestgreen}{\bfseries 98.5}/\textcolor{bestgreen}{\bfseries 100.0} & 85.7/95.5/\textcolor{secondblue}{\bfseries 98.5} & 78.9/91.0/94.7 & \textcolor{bestgreen}{\bfseries 88.0}/\textcolor{secondblue}{\bfseries 96.2}/\textcolor{bestgreen}{\bfseries 100.0} \\
TD09 & 99 & 5/10/20 & 50.5/68.7/75.8 & 54.5/72.7/79.8 & 50.5/69.7/71.7 & 69.7/\textcolor{bestgreen}{\bfseries 100.0}/\textcolor{bestgreen}{\bfseries 100.0} & \textcolor{secondblue}{\bfseries 73.7}/\textcolor{secondblue}{\bfseries 97.0}/\textcolor{bestgreen}{\bfseries 100.0} & 52.5/80.8/\textcolor{secondblue}{\bfseries 93.9} & \textcolor{bestgreen}{\bfseries 89.9}/\textcolor{bestgreen}{\bfseries 100.0}/\textcolor{bestgreen}{\bfseries 100.0} \\
TD10 & 286 & 5/10/20 & 62.6/90.2/93.0 & 64.0/90.2/95.8 & 64.0/89.2/93.4 & 66.1/\textcolor{secondblue}{\bfseries 95.5}/\textcolor{bestgreen}{\bfseries 99.0} & 64.0/92.3/\textcolor{secondblue}{\bfseries 97.9} & \textcolor{secondblue}{\bfseries 68.9}/91.6/94.8 & \textcolor{bestgreen}{\bfseries 72.0}/\textcolor{bestgreen}{\bfseries 97.2}/\textcolor{bestgreen}{\bfseries 99.0} \\
TD11 & 187 & 5/10/20 & \textcolor{secondblue}{\bfseries 83.4}/97.3/98.4 & 79.7/96.3/98.4 & 75.9/95.7/98.9 & 75.4/98.4/\textcolor{bestgreen}{\bfseries 100.0} & 75.4/97.3/\textcolor{secondblue}{\bfseries 99.5} & 80.7/\textcolor{secondblue}{\bfseries 98.9}/\textcolor{secondblue}{\bfseries 99.5} & \textcolor{bestgreen}{\bfseries 91.4}/\textcolor{bestgreen}{\bfseries 100.0}/\textcolor{bestgreen}{\bfseries 100.0} \\
\cmidrule(lr){1-10}
\textbf{Overall} & 2050 & 5/10/20 & 58.9/81.7/90.3 & 59.2/81.9/90.7 & 58.4/81.2/87.3 & 62.7/\textcolor{secondblue}{\bfseries 90.6}/\textcolor{bestgreen}{\bfseries 98.0} & \textcolor{secondblue}{\bfseries 63.1}/87.5/96.7 & 59.0/83.0/92.0 & \textcolor{bestgreen}{\bfseries 69.9}/\textcolor{bestgreen}{\bfseries 91.3}/\textcolor{secondblue}{\bfseries 98.0} \\
\multicolumn{3}{l}{Mean corr./PnP inl.} & 563/276 & 569/259 & 646/316 & 952/314 & \textcolor{secondblue}{\bfseries 954}/\textcolor{secondblue}{\bfseries 339} & \textcolor{bestgreen}{\bfseries 1744}/\textcolor{bestgreen}{\bfseries 621} & 500/309 \\ 
\midrule
\multicolumn{10}{l}{\textit{FGI-Masala}} \\
FGI-60-2 & 348 & 5/10/20 & 36.5/56.3/65.5 & 36.8/57.8/65.2 & 48.3/62.4/71.0 & 44.5/62.6/75.6 & \textcolor{secondblue}{\bfseries 51.4}/\textcolor{secondblue}{\bfseries 70.4}/\textcolor{secondblue}{\bfseries 79.3} & 38.2/54.6/61.8 & \textcolor{bestgreen}{\bfseries 72.7}/\textcolor{bestgreen}{\bfseries 90.5}/\textcolor{bestgreen}{\bfseries 96.6} \\
FGI-60-3 & 250 & 5/10/20 & 41.2/62.4/72.4 & 42.8/60.4/72.4 & 55.2/72.0/78.0 & 46.8/70.8/83.2 & \textcolor{secondblue}{\bfseries 58.8}/\textcolor{secondblue}{\bfseries 80.4}/\textcolor{secondblue}{\bfseries 88.4} & 43.6/63.2/69.2 & \textcolor{bestgreen}{\bfseries 77.2}/\textcolor{bestgreen}{\bfseries 93.2}/\textcolor{bestgreen}{\bfseries 96.8} \\
FGI-60-4 & 234 & 5/10/20 & 28.2/50.0/68.4 & 27.8/48.7/68.4 & 35.0/55.1/69.2 & 33.3/63.2/81.6 & \textcolor{secondblue}{\bfseries 44.4}/\textcolor{secondblue}{\bfseries 73.1}/\textcolor{bestgreen}{\bfseries 91.0} & 25.2/52.6/76.9 & \textcolor{bestgreen}{\bfseries 54.3}/\textcolor{bestgreen}{\bfseries 73.5}/\textcolor{secondblue}{\bfseries 88.0} \\
FGI-80-2 & 357 & 5/10/20 & 40.3/70.6/96.1 & 38.1/70.9/96.1 & 40.6/76.5/96.9 & 41.7/73.9/97.2 & 36.7/77.3/98.6 & \textcolor{secondblue}{\bfseries 56.0}/\textcolor{secondblue}{\bfseries 84.9}/\textcolor{secondblue}{\bfseries 98.9} & \textcolor{bestgreen}{\bfseries 58.0}/\textcolor{bestgreen}{\bfseries 92.7}/\textcolor{bestgreen}{\bfseries 99.4} \\
FGI-80-3 & 289 & 5/10/20 & 58.8/91.3/99.3 & 56.1/91.7/99.0 & \textcolor{secondblue}{\bfseries 64.4}/\textcolor{bestgreen}{\bfseries 94.5}/\textcolor{secondblue}{\bfseries 99.7} & 60.6/93.1/99.0 & 64.0/93.4/99.3 & 63.0/92.7/\textcolor{bestgreen}{\bfseries 100.0} & \textcolor{bestgreen}{\bfseries 72.0}/\textcolor{secondblue}{\bfseries 94.1}/99.3 \\
FGI-80-4 & 254 & 5/10/20 & 35.8/62.2/89.0 & 36.2/63.4/88.2 & 35.4/62.2/87.0 & 32.3/\textcolor{secondblue}{\bfseries 65.7}/90.6 & 33.1/64.6/\textcolor{bestgreen}{\bfseries 96.1} & \textcolor{secondblue}{\bfseries 41.3}/62.6/\textcolor{secondblue}{\bfseries 94.5} & \textcolor{bestgreen}{\bfseries 50.8}/\textcolor{bestgreen}{\bfseries 79.1}/\textcolor{bestgreen}{\bfseries 96.1} \\
FGI-100-2 & 387 & 5/10/20 & 39.5/\textcolor{secondblue}{\bfseries 82.9}/\textcolor{bestgreen}{\bfseries 100.0} & 40.8/80.6/\textcolor{secondblue}{\bfseries 99.7} & 37.0/78.8/\textcolor{secondblue}{\bfseries 99.7} & \textcolor{secondblue}{\bfseries 42.4}/80.6/99.5 & 38.8/77.0/\textcolor{secondblue}{\bfseries 99.7} & 39.8/74.4/96.6 & \textcolor{bestgreen}{\bfseries 60.2}/\textcolor{bestgreen}{\bfseries 91.2}/\textcolor{secondblue}{\bfseries 99.7} \\
FGI-100-3 & 327 & 5/10/20 & 61.8/90.8/\textcolor{bestgreen}{\bfseries 100.0} & 59.0/90.8/\textcolor{secondblue}{\bfseries 99.7} & 63.0/\textcolor{secondblue}{\bfseries 94.8}/\textcolor{secondblue}{\bfseries 99.7} & 54.1/88.4/\textcolor{secondblue}{\bfseries 99.7} & 57.2/92.4/\textcolor{secondblue}{\bfseries 99.7} & \textcolor{secondblue}{\bfseries 72.5}/93.0/\textcolor{bestgreen}{\bfseries 100.0} & \textcolor{bestgreen}{\bfseries 79.2}/\textcolor{bestgreen}{\bfseries 97.6}/\textcolor{bestgreen}{\bfseries 100.0} \\
FGI-100-4 & 275 & 5/10/20 & 34.2/66.2/94.2 & 35.3/72.0/93.1 & 38.2/\textcolor{secondblue}{\bfseries 73.1}/\textcolor{secondblue}{\bfseries 96.4} & 36.4/69.5/93.1 & 40.4/69.5/\textcolor{bestgreen}{\bfseries 97.8} & \textcolor{secondblue}{\bfseries 41.5}/68.7/94.9 & \textcolor{bestgreen}{\bfseries 51.3}/\textcolor{bestgreen}{\bfseries 80.7}/\textcolor{secondblue}{\bfseries 96.4} \\
\cmidrule(lr){1-10}
\textbf{Overall} & 2721 & 5/10/20 & 42.3/71.4/88.1 & 41.8/71.7/87.8 & 46.4/75.2/89.5 & 44.0/74.8/91.6 & 47.0/\textcolor{secondblue}{\bfseries 77.8}/\textcolor{secondblue}{\bfseries 94.6} & \textcolor{secondblue}{\bfseries 47.5}/72.8/88.6 & \textcolor{bestgreen}{\bfseries 64.3}/\textcolor{bestgreen}{\bfseries 88.9}/\textcolor{bestgreen}{\bfseries 97.3} \\
\multicolumn{3}{l}{Mean corr./PnP inl.} & 233/92 & 245/92 & 370/178 & 327/120 & 429/185 & \textcolor{bestgreen}{\bfseries 709}/\textcolor{bestgreen}{\bfseries 270} & \textcolor{secondblue}{\bfseries 500}/\textcolor{secondblue}{\bfseries 211} \\ 
\midrule
\multicolumn{10}{l}{\textit{MUN-FRL}} \\
MUN-3 & 153 & 10/20/40 & 14.4/34.0/60.1 & 8.5/30.1/50.3 & 5.9/17.0/37.3 & \textcolor{secondblue}{\bfseries 26.1}/53.6/77.8 & 24.8/\textcolor{bestgreen}{\bfseries 56.9}/\textcolor{secondblue}{\bfseries 82.4} & 13.7/28.8/52.9 & \textcolor{bestgreen}{\bfseries 27.5}/\textcolor{secondblue}{\bfseries 56.2}/\textcolor{bestgreen}{\bfseries 85.0} \\
MUN-4 & 158 & 10/20/40 & 19.0/41.1/45.6 & 17.7/39.2/45.6 & 20.9/46.8/50.6 & \textcolor{bestgreen}{\bfseries 24.1}/51.9/57.0 & 20.3/\textcolor{secondblue}{\bfseries 57.6}/\textcolor{secondblue}{\bfseries 63.9} & 15.2/36.7/39.9 & \textcolor{secondblue}{\bfseries 22.8}/\textcolor{bestgreen}{\bfseries 65.8}/\textcolor{bestgreen}{\bfseries 74.7} \\
MUN-5 & 77 & 10/20/40 & 24.7/35.1/55.8 & 22.1/40.3/45.5 & 31.2/41.6/55.8 & 27.3/33.8/49.4 & \textcolor{bestgreen}{\bfseries 42.9}/\textcolor{bestgreen}{\bfseries 68.8}/\textcolor{bestgreen}{\bfseries 93.5} & 7.8/11.7/18.2 & \textcolor{secondblue}{\bfseries 33.8}/\textcolor{secondblue}{\bfseries 46.8}/\textcolor{secondblue}{\bfseries 68.8} \\
MUN-6 & 408 & 10/20/40 & 23.0/27.2/30.1 & 24.8/29.7/32.6 & 33.8/36.3/37.5 & 27.5/34.8/38.2 & \textcolor{secondblue}{\bfseries 38.2}/\textcolor{secondblue}{\bfseries 50.0}/\textcolor{secondblue}{\bfseries 57.1} & 24.0/29.2/31.1 & \textcolor{bestgreen}{\bfseries 42.4}/\textcolor{bestgreen}{\bfseries 57.1}/\textcolor{bestgreen}{\bfseries 75.0} \\
\cmidrule(lr){1-10}
\textbf{Overall} & 796 & 10/20/40 & 20.7/32.0/41.5 & 20.0/32.7/39.8 & 25.6/35.2/41.8 & 26.5/41.7/50.6 & \textcolor{secondblue}{\bfseries 32.5}/\textcolor{secondblue}{\bfseries 54.6}/\textcolor{secondblue}{\bfseries 66.8} & 18.7/28.9/35.8 & \textcolor{bestgreen}{\bfseries 34.8}/\textcolor{bestgreen}{\bfseries 57.7}/\textcolor{bestgreen}{\bfseries 76.3} \\
\multicolumn{3}{l}{Mean corr./PnP inl.} & 113/50 & 111/48 & 161/86 & 197/69 & \textcolor{secondblue}{\bfseries 318}/\textcolor{secondblue}{\bfseries 123} & 136/59 & \textcolor{bestgreen}{\bfseries 500}/\textcolor{bestgreen}{\bfseries 136} \\ 
\midrule
\multicolumn{10}{l}{\textit{OrthoLoC and MovingDrone (FP32 sparse matching, 512 keypoints per image, maximum side 640 px)}} \\
OrthoLoC & 1591 & 5/10/20 & 84.9/88.0/89.8 & 86.0/90.1/92.5 & 81.8/84.7/86.3 & 85.9/89.6/92.6 & 86.9/\textcolor{secondblue}{\bfseries 90.9}/\textcolor{secondblue}{\bfseries 93.1} & \textcolor{secondblue}{\bfseries 88.9}/90.4/91.8 & \textcolor{bestgreen}{\bfseries 93.9}/\textcolor{bestgreen}{\bfseries 95.6}/\textcolor{bestgreen}{\bfseries 97.3} \\
MovingDrone & 1122 & 5/10/20 & 60.0/70.5/74.3 & 62.3/71.5/76.0 & 54.4/62.2/66.0 & 69.1/77.2/81.7 & 66.7/\textcolor{secondblue}{\bfseries 79.1}/\textcolor{secondblue}{\bfseries 84.2} & \textcolor{secondblue}{\bfseries 69.2}/74.8/77.2 & \textcolor{bestgreen}{\bfseries 99.8}/\textcolor{bestgreen}{\bfseries 100.0}/\textcolor{bestgreen}{\bfseries 100.0} \\
\midrule
\multicolumn{3}{l}{RTX 5080 latency (ms)} & \multicolumn{5}{c}{12.3 (mean over five LG checkpoints, TensorRT FP16)} & 12.7 & 434.3 \\
\multicolumn{3}{l}{RK3588 latency (ms)} & \multicolumn{5}{c}{445.1 (shared LG RKNN export, up to 500 keypoints)} & 6745.8 & -- \\
\bottomrule
\end{tabular*}
\par\vspace{2pt}
\parbox{\textwidth}{\scriptsize Green and blue mark the best and second-best localization rates. TD, FGI, and MUN use shared map offsets fitted on the evaluation data.
For OrthoLoC and MovingDrone, each rate is the fraction of all official queries with horizontal camera-center error within the indicated threshold. Failed queries count as misses.}
\end{table*}

\begin{figure*}[!t]
\centering
\includegraphics[width=\textwidth]{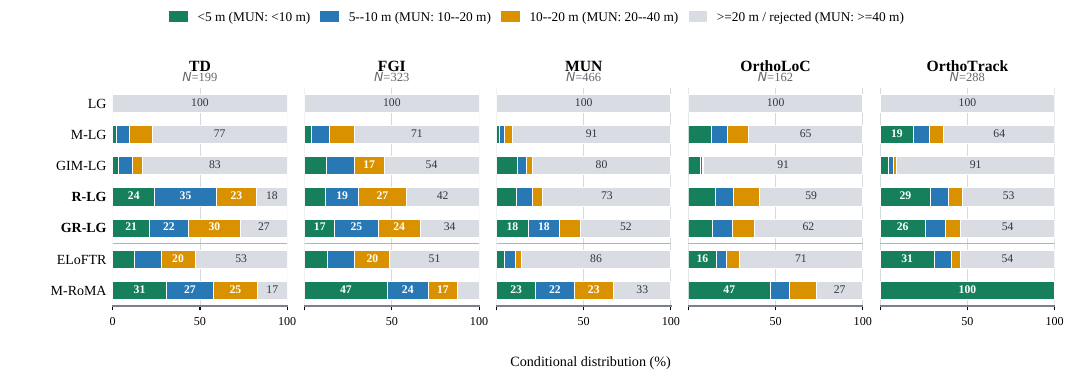}
\caption{Conditional recovery distributions on native-LG hard frames.
Bars show disjoint error bins and sum to 100\%, with the request count
above each dataset panel. Gray denotes unresolved requests.
The OrthoTrack panel uses its MovingDrone keyframes.}
\label{fig:conditional_recovery_by_sequence}
\end{figure*}

\begin{figure*}[!t]
\centering
\includegraphics[width=0.90\textwidth]{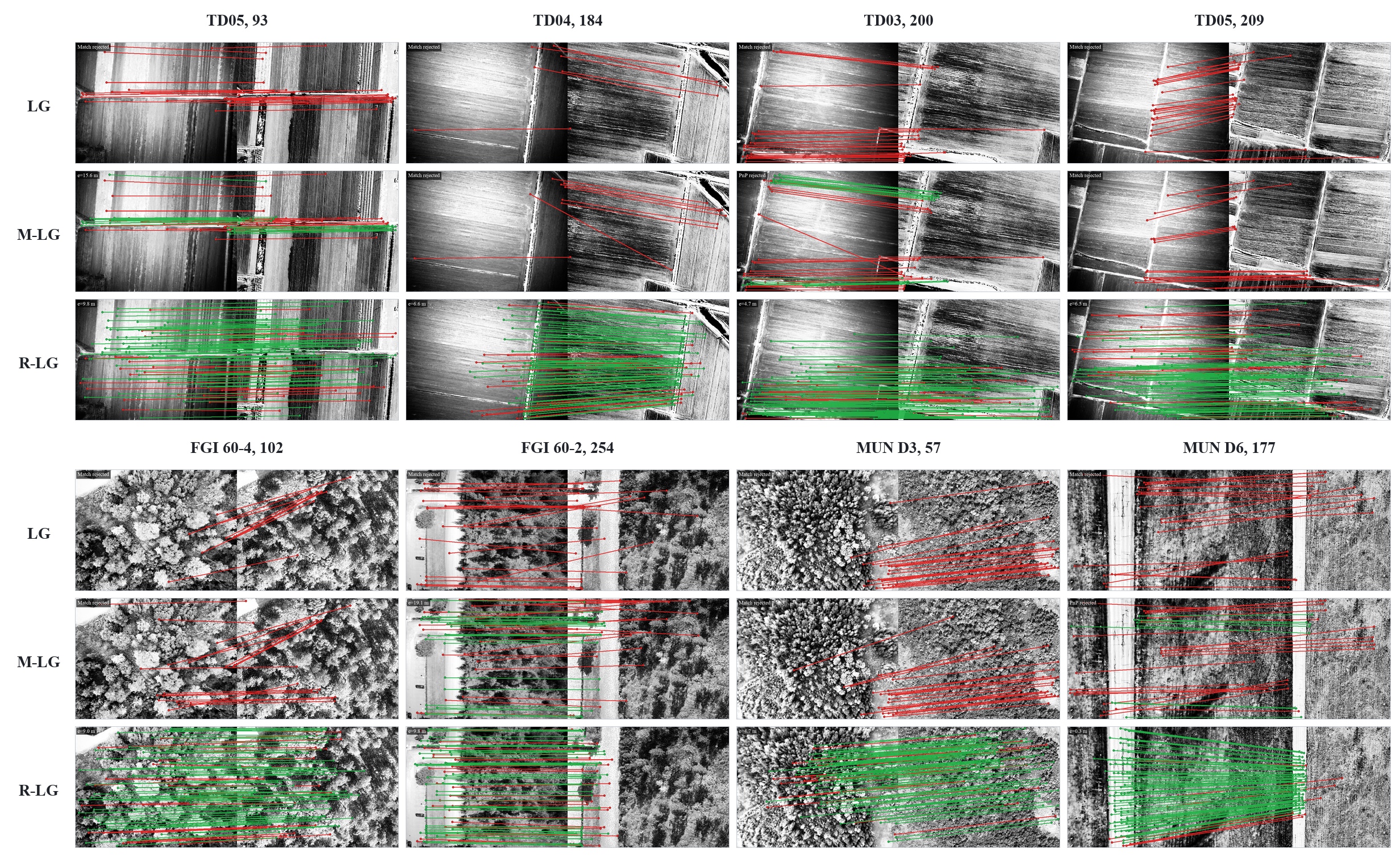}
\caption{Single-frame localization on four TD, two FGI, and two MUN
pairs. On each pair, LG fails to produce an accepted pose and R-LG
estimates the horizontal position to within 10~m.
Green and red denote homography inliers and rejected matches, respectively.
For clarity, each panel shows up to 80 top-ranked inliers and 24 rejected
matches. Geometric verification uses the full set of matches.}
\label{fig:matcher_recovery}
\label{subsec:matching_examples}
\end{figure*}

For single-frame localization (Table~\ref{tab:matcher_pnp_ablation}),
a calibrated PnP solver estimates each pose
independently from verified correspondences in the original image
coordinates, without including VIO fusion or trajectory alignment.
For trajectory estimation (Table~\ref{tab:td_trajectory_accuracy}),
EdgeVPS fuses subsequent pixel observations of map-associated VIO
tracks (Sec.~\ref{subsec:ci_satellite_feature}).

On TD, FGI, and MUN, the five LightGlue variants
share SuperPoint, $640\times480$ inputs, and a 2000-feature cap.
Only the matcher weights vary among these five models. EfficientLoFTR (ELoFTR) uses its official Optimized
checkpoint at the same resolution, and MINIMA-RoMa (M-RoMA) retains its released
dense configuration. Native 16-bit floating-point (FP16) outputs on
RTX~5080 pass through common geometric verification, ENU lifting, PnP,
and acceptance code. Camera calibration is shared, while network-specific
preprocessing may differ. TD is sampled at 0.25 Hz and FGI at 1 Hz.
TD and FGI use horizontal-error thresholds of 5, 10, and 20 m.
MUN queries are restricted to heights over 40~m above ground level (AGL), with thresholds
of 10, 20, and 40 m. OrthoLoC and MovingDrone use 512-keypoint
32-bit floating-point (FP32) sparse matching and a dual universal
sample consensus (USAC) PnP solver at
5, 10, and 20 m horizontal camera-center error thresholds. Within each dataset,
all methods use the same requests, including matcher and PnP failures
in the localization-rate denominator. Each overall rate in
Table~\ref{tab:matcher_pnp_ablation} pools queries across all sequences
in the dataset.

For TD, FGI, and MUN, we estimate a shared map translation on the
evaluation data. For accepted PnP poses from native LightGlue (LG),
M-LG, and R-LG, we subtract the reference IMU position from the
estimate. The median
of the finite residuals along each axis defines an offset per TD or FGI
region and per MUN flight. All seven methods use the same correction.
MUN headings are converted to the rendering convention
using the recorded navigation data. OrthoLoC and MovingDrone use the
original map coordinates.

For trajectory estimation, TD01--TD08 use the Rockchip Neural Network
(RKNN) version of the matcher on the RK3588, whose neural processing
unit (NPU) is rated at 6~TOPS for INT8
operations~\cite{rockchip_rk3588},
while TD09--TD11 and the FGI/MUN replays use host TensorRT.

\subsection{Cross-Dataset Aerial-to-Satellite Matching}
\label{subsec:exp_matching}

We compare R-LG and GR-LG with their respective initial models,
native LG~\cite{lightglue},
ELoFTR~\cite{eloftr}, and the dense teacher M-RoMA~\cite{minima,roma}.

On the same 2,050 queries across all 11 TD sequences,
the 20-m localization success rate rose from 90.7\% before
distillation (\mbox{M-LG}) to 98.0\% after distillation (\mbox{R-LG})
(Table~\ref{tab:matcher_pnp_ablation}).
The distilled model localized 2,010 queries within 20~m,
compared with 1,859 for \mbox{M-LG} and 2,008 for the dense teacher.
The gain over \mbox{M-LG} varies with the scene and threshold. It amounts to
3.8 percentage points on FGI at 20~m (87.8\% to 91.6\%) and 10.8 points
on MUN at 40~m (39.8\% to 50.6\%). On OrthoLoC, the \mbox{10-m} localization
rate is 89.6\% for \mbox{R-LG} and 90.1\% for \mbox{M-LG}. With GIM-LG initialization,
the 20-m rate improves from 86.3\% to 93.1\% on OrthoLoC and
from 66.0\% to 84.2\% on MovingDrone.

To measure recovery on a fixed subset, we select queries for which
native LG yields no accepted pose or misses the 20-m threshold
(40~m on MUN). Of the 199 hard TD queries in
Fig.~\ref{fig:conditional_recovery_by_sequence}, \mbox{M-LG} localized
45 (22.6\%) within 20~m before distillation and \mbox{R-LG} localized
164 (82.4\%) afterward.
The dense teacher retains an advantage on FGI and MUN
(Fig.~\ref{fig:conditional_recovery_by_sequence}). On FGI, 17\% of
the 323 selected queries remain unresolved at 20~m with the teacher,
compared with 42\% with R-LG. On MUN, the corresponding shares
at 40~m are 33\% and 73\% across 466 queries.
Figure~\ref{fig:matcher_recovery} shows eight examples in which LG
fails the feature-count or geometric check and R-LG achieves a
horizontal position error of at most 10~m.

\begin{table}[!t]
\centering
\caption{LightGlue depth: matching latency and localization rate.}
\label{tab:lg_depth_accuracy_latency}
\footnotesize
\setlength{\tabcolsep}{3pt}
\renewcommand{\arraystretch}{1.05}
\begin{tabular*}{\columnwidth}{@{\extracolsep{\fill}}rlrrrr@{}}
\toprule
Layers & Target & Latency & \multicolumn{3}{c}{Localization rate (\%)} \\
 & & (ms) & 5 m & 10 m & 20 m \\
\midrule
9 & Hard & 21.5 & 87.0 & 90.5 & 93.1 \\
9 & Soft (ours) & 21.6 & 86.5 & 90.7 & 93.3 \\
\addlinespace[2pt]
6 & Hard & 19.7 & 85.9 & 89.5 & 91.7 \\
6 & Soft (ours) & 19.7 & 86.4 & 89.4 & 92.1 \\
\addlinespace[2pt]
3 & Hard & 17.6 & 83.5 & 87.4 & 89.1 \\
3 & Soft (ours) & 17.6 & 84.5 & 87.5 & 89.3 \\
\bottomrule
\end{tabular*}
\par\vspace{2pt}
\parbox{\columnwidth}{\scriptsize Rates use horizontal camera-center error
over all 1591 OrthoLoC test pairs, including failures.
All variants run on an RTX~5080 in PyTorch FP32 with 512 keypoints
per image and the longer side resized to 640 pixels.
Timing includes in-memory image preparation, feature extraction,
matching, and correspondence transfer. It excludes disk I/O and PnP.}
\end{table}

A separate OrthoLoC ablation (Table~\ref{tab:lg_depth_accuracy_latency})
varies the number of LightGlue transformer layers and the target assignment. All six
variants start from GIM-LG and are fine-tuned for two epochs on the same
11,933 training pairs, with $\lambda_r=0.35$. Hard targets replace
$Q_{ij}$ in~\eqref{eq:roma_soft_label} by a one-hot assignment to the
nearest eligible keypoint. Reliability weighting, rejection and retention
supervision, and the PnP protocol are otherwise shared. On RTX~5080,
the six-layer soft-target student retains nearly the nine-layer student's
5-m rate (86.4\% versus 86.5\%) while reducing mean FP32 latency from
21.6 to 19.7 ms. Three layers further reduce latency to 17.6 ms, but
the 20-m rate falls from 93.3\% to 89.3\%. At three layers, soft targets
improve the 5-m rate from 83.5\% to 84.5\% over hard targets at comparable
latency. At greater depths, the differences are small and mixed. At each fixed depth, this
comparison isolates the target assignment. The hard-frame recovery rates
above evaluate the complete training procedure.

LightGlue has approximately one-fifteenth of ELoFTR's latency on the
RK3588 NPU. At $640\times480$, RKNN exports take 445.1 ms for LG and 6745.8 ms
for ELoFTR. The LG export uses up to 500 features. The native-FP16
accuracy evaluation uses up to 2000. ELoFTR's sequential coarse and fine
NPU graphs account for most of its latency, at approximately 3.16 s and
2.82 s. LG executes its two SuperPoint branches concurrently on separate
NPU cores. On RTX~5080, FP16 TensorRT latency is 12.3 ms for the shared LG
graph (averaged across five checkpoints) and 12.7 ms for Optimized ELoFTR.
Native M-RoMA takes 434.3 ms on the GPU. Its RKNN export is unavailable.

Platform timings use 50 fixed TD03 pairs and end at correspondence
output. View rendering, geometric verification, PnP, and filtering
are outside this timing interval. RTX~5080 timing includes
cached image loading and serialization, whereas RK3588 timing starts
from in-memory images. Latencies are compared within each platform.

R-LG recovers additional geographic observations while preserving sparse
onboard inference. EdgeVPS uses R-LG for map association in the trajectory
and onboard evaluations.

\subsection{Trajectory Accuracy and Fusion Cost}
\label{subsec:exp_vio}
\setcounter{dbltopnumber}{2}

We evaluate the trajectory accuracy and computational cost of continuous
state estimation.
EdgeVPS is compared with OpenVINS~\cite{openvins}, used as the VIO-only
baseline, satellite-image-aided GeoVINS~\cite{geovins},
VINS-Fusion~\cite{vinsfusion}, and SVO-GPS~\cite{svo_gps}.
The evaluation covers the TD, FGI, and MUN datasets introduced in
Sec.~\ref{subsec:exp_setup}.

\subsubsection{Trajectory Accuracy}

\begin{table}[!t]
\centering
\caption{Trajectory accuracy: ATE (m) / yaw RMSE ($^\circ$).}
\label{tab:td_trajectory_accuracy}
\fontsize{7.4}{9.2}\selectfont
\setlength{\tabcolsep}{0.1pt}
\renewcommand{\arraystretch}{1.13}
\newcommand{\tbii}[1]{\textcolor{bestgreen}{\bfseries #1}}
\newcommand{\tsii}[1]{\textcolor{secondblue}{\bfseries #1}}
\begin{tabular*}{\columnwidth}{@{\extracolsep{\fill}}l@{\hspace{1.2pt}}ccccc@{}}
\toprule
\multicolumn{6}{c}{\textit{GeoVINS-TD}} \\
Seq. & \shortstack{VIO-only\\\cite{openvins}} & \shortstack{GeoVINS\\\cite{geovins}} & \shortstack{VINS-Fusion\\\cite{vinsfusion}} & \shortstack{SVO-GPS\\\cite{svo_gps}} & \textbf{Ours} \\
\midrule
TD01 & 74.494/2.270 & \tsii{6.145}/\tsii{0.810} & Fail & Fail & \tbii{4.451}/\tbii{0.672} \\
TD02 & 39.597/0.962 & \tsii{3.624}/\tbii{0.329} & 8.281/7.645 & \tbii{2.856}/0.709 & 4.973/\tsii{0.468} \\
TD03 & Fail & \tbii{4.242}/\tbii{0.369} & Fail & Fail & \tsii{4.993}/\tsii{0.423} \\
TD04 & 44.580/1.498 & 7.501/\tsii{0.472} & 4.044/3.426 & \tbii{1.662}/0.615 & \tsii{4.032}/\tbii{0.393} \\
TD05 & Fail & 9.465/\tsii{0.440} & 12.663/4.652 & \tbii{1.656}/0.460 & \tsii{6.138}/\tbii{0.400} \\
TD06 & 19.243/0.987 & \tbii{3.737}/\tbii{0.334} & 5.932/11.148 & \tsii{4.897}/1.484 & 5.052/\tsii{0.378} \\
TD07 & 46.717/0.905 & \tsii{4.434}/\tsii{0.351} & 6.968/4.854 & 15.000/40.694 & \tbii{3.815}/\tbii{0.290} \\
TD08 & 17.025/1.033 & 4.989/\tbii{0.274} & 8.358/1.787 & \tbii{2.988}/15.051 & \tsii{3.362}/\tsii{0.283} \\
TD09 & 18.098/0.795 & \tsii{6.054}/\tsii{0.747} & Fail & Fail & \tbii{4.470}/\tbii{0.609} \\
TD10 & 24.445/0.686 & \tsii{5.704}/\tsii{0.517} & Fail & Fail & \tbii{3.789}/\tbii{0.438} \\
TD11 & Fail & \tsii{4.961}/\tbii{2.255} & 33.896/8.481 & Fail & \tbii{3.618}/\tsii{3.069} \\
\midrule
\multicolumn{6}{c}{\textit{FGI-Masala}} \\
Seq. & \shortstack{VIO-only\\\cite{openvins}} & \shortstack{GeoVINS\\\cite{geovins}} & \shortstack{VINS-Fusion\\Half~\cite{vinsfusion}} & \shortstack{SVO-GPS\\Half~\cite{svo_gps}} & \textbf{Ours} \\
\midrule
60-2 & 15.485/2.521 & \tbii{1.322}/\tsii{0.594} & 11.610/2.576 & \tsii{2.488}/\tbii{0.586} & 3.499/2.274 \\
60-3 & 7.877/\tsii{1.273} & \tbii{1.350}/\tbii{0.717} & 13.658/1.990 & 5.990/1.418 & \tsii{2.750}/2.337 \\
60-4 & 14.224/2.646 & \tsii{9.499}/2.868 & 15.280/2.757 & 10.582/\tsii{1.751} & \tbii{2.352}/\tbii{1.674} \\
80-2 & 11.070/2.611 & \tbii{1.149}/\tsii{0.784} & 16.401/2.025 & 1.868/\tbii{0.602} & \tsii{1.687}/1.118 \\
80-3 & 4.203/\tbii{2.289} & \tbii{1.838}/\tsii{2.385} & 16.552/5.380 & 21.956/5.062$^{\dagger}$ & \tsii{2.252}/2.443 \\
80-4 & 14.749/1.249 & \tbii{1.745}/\tsii{0.782} & 17.304/1.694 & 4.784/\tbii{0.666} & \tsii{2.011}/0.865 \\
100-2 & 17.272/1.059 & \tsii{1.942}/1.200 & Fail & \tbii{1.391}/\tbii{0.792} & 2.695/\tsii{0.794} \\
100-3 & 8.065/\tsii{1.848} & \tbii{2.050}/2.507 & 27.217/4.061 & 3.494/\tbii{1.808} & \tsii{2.296}/1.949 \\
100-4 & 11.672/\tsii{0.713} & \tbii{1.852}/\tbii{0.605} & Fail & 4.578/0.755 & \tsii{2.651}/0.768 \\
\midrule
\multicolumn{6}{c}{\textit{MUN-FRL}} \\
Seq. & \shortstack{VIO-only\\\cite{openvins}} & \shortstack{GeoVINS\\\cite{geovins}} & \shortstack{VINS-Fusion\\Half~\cite{vinsfusion}} & \shortstack{SVO-GPS\\Half~\cite{svo_gps}} & \textbf{Ours} \\
\midrule
D3 & 88.513/19.714 & 69.086/17.985 & \tbii{23.321}/20.561 & 41.305/\tbii{12.235} & \tsii{24.005}/\tsii{12.518} \\
D4 & 95.727/15.426 & 31.465/\tbii{7.308} & \tsii{20.810}/11.430 & 26.679/8.496 & \tbii{16.859}/\tsii{7.516} \\
D5 & 46.345/13.254 & \tsii{40.204}/\tsii{8.924} & Fail & 27.582/10.598$^{\dagger}$ & \tbii{12.451}/\tbii{4.043} \\
D6 & 101.563/26.156 & \tsii{29.618}/\tbii{12.534} & 33.993/18.622 & 66.622/16.129 & \tbii{21.956}/\tsii{14.513} \\
\bottomrule
\end{tabular*}
\par\vspace{2pt}
\begin{minipage}{\columnwidth}
\scriptsize
On FGI and MUN, Half denotes GNSS position aiding for VINS-Fusion
and SVO-GPS during the first half of the evaluation interval only.
Both halves are scored. Fail denotes divergence or tracking loss.
$\dagger$ marks incomplete trajectories excluded from ranking.
\end{minipage}
\end{table}

\begin{figure*}[!t]
\centering
\includegraphics[width=\textwidth]{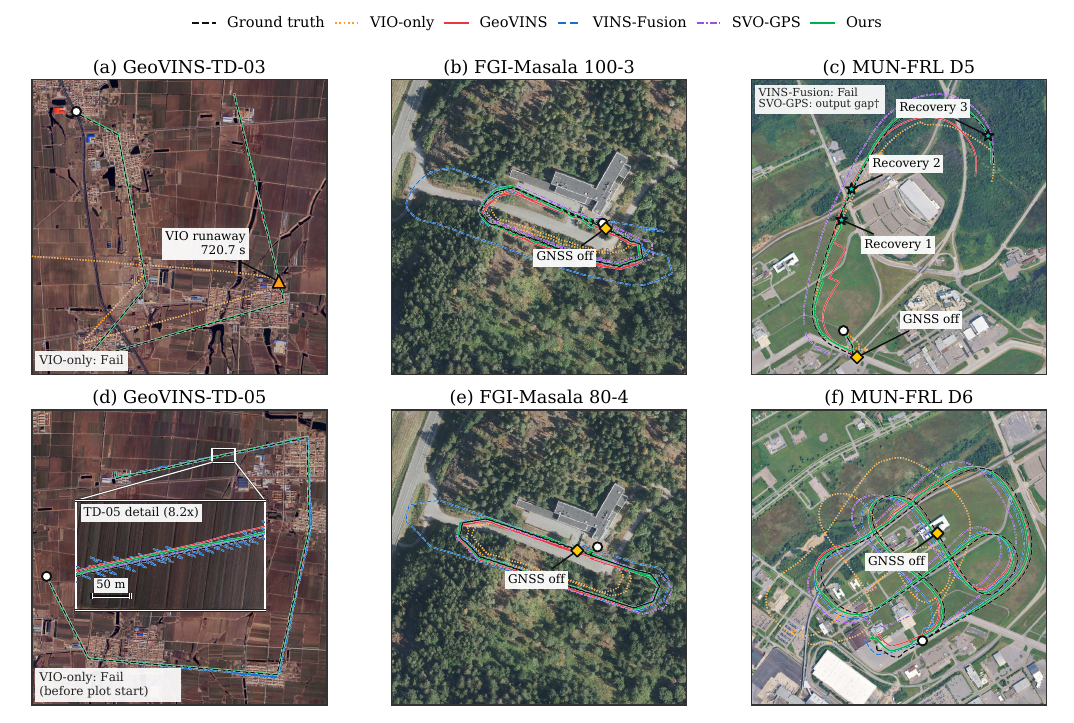}
\caption{Trajectories after position--yaw alignment. Each panel starts
at the latest start time among the displayed trajectories and the
reference. Each trajectory retains its own end time. TD results for
VINS-Fusion and SVO-GPS are from~\cite{geovins}. Diamonds mark their
GNSS cutoff on FGI and MUN. (a) The TD03 VIO trajectory uses startup
alignment and diverges at 720.7~s. (c) Stars mark three verified
retrievals followed by a return to local tracking. The longest gap in
SVO-GPS output is 2.27~s ($\dagger$ in Table~\ref{tab:td_trajectory_accuracy}).
(d) VIO fails before the plotted interval.}
\label{fig:trajectory_satellite_comparison}
\end{figure*}

\begin{figure*}[!t]
\centering
\includegraphics[width=\textwidth]{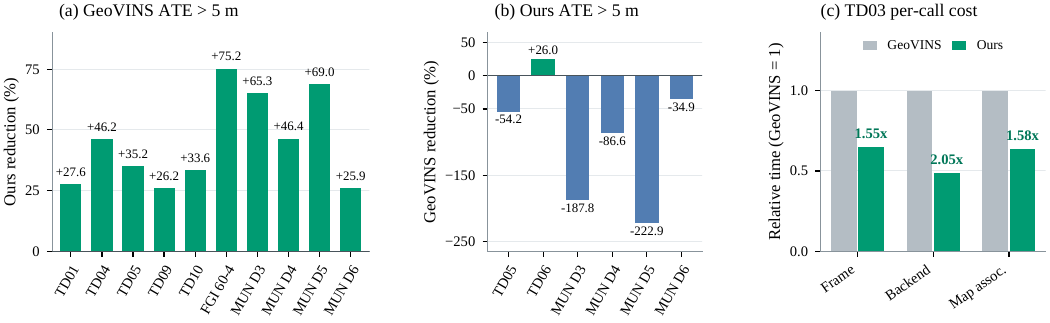}
\caption{ATE reductions and processing times.
(a) EdgeVPS ATE reduction relative to GeoVINS on the ten sequences with
GeoVINS ATE above 5~m. (b) GeoVINS ATE reduction relative to EdgeVPS
on the six sequences with EdgeVPS ATE above 5~m. Negative values in (b)
indicate higher GeoVINS error.
(c) TD03 per-call median processing time normalized by GeoVINS.}
\label{fig:backend_edge_summary}
\end{figure*}

Table~\ref{tab:td_trajectory_accuracy} reports absolute trajectory error
(ATE), measured as the RMSE of 3-D position, together with yaw RMSE.
Mean ATE is the arithmetic mean of the per-sequence 3-D position RMSEs.
For each dataset, we divide the difference between the GeoVINS and
EdgeVPS means by the GeoVINS mean to obtain the relative reduction.
Green and blue mark the best and second-best results.
On FGI, we score the overlap of the estimated and reference trajectories
in the selected high-altitude interval after the 25-s startup period,
excluding descent.
The MUN trajectory evaluation includes descent and hover.
The TD results for GeoVINS, VINS-Fusion, and SVO-GPS are taken
from~\cite{geovins}, where the latter two methods use GPS measurements.
On FGI and MUN, VINS-Fusion and SVO-GPS use visual and inertial
measurements throughout the evaluation interval. GNSS position updates
for both baselines stop at the midpoint of this interval (Half).
FGI supplies recorded GPS. For MUN, we simulate GNSS
at 5~Hz by adding independent Gaussian noise with a 2-m standard
deviation to post-processed kinematic (PPK) positions. The reference
trajectory used for scoring remains unchanged.

EdgeVPS completes all eleven TD sequences and achieves lower ATE than
GeoVINS on eight. Mean ATE falls from 5.532~m for GeoVINS to 4.427~m
for EdgeVPS (20.0\%). The reductions on TD01, TD04, and TD05 are
27.6\%, 46.2\%, and 35.2\%, respectively.

On FGI, GeoVINS achieves lower ATE on eight of the nine flights.
On flight 60-4, ATE is 9.499~m for GeoVINS and 2.352~m for EdgeVPS.
Across all nine flights, mean ATE is similar for GeoVINS (2.527~m)
and EdgeVPS (2.466~m).

On all four low-altitude MUN flights, EdgeVPS achieves lower ATE than
both GeoVINS and OpenVINS. Mean ATE falls from 42.593~m for GeoVINS
to 18.818~m for EdgeVPS (55.8\%). GeoVINS has lower yaw RMSE on D4
and D6.

EdgeVPS achieves lower ATE than both GNSS-aided baselines
under the Half setting on FGI 60-4 and 80-4 and MUN D4 and D6.
On MUN D3, VINS-Fusion (Half) has lower ATE (23.321 versus 24.005~m).

Figure~\ref{fig:backend_edge_summary}(a) shows the ten sequences with
GeoVINS ATE above 5~m across the three datasets. EdgeVPS reduces ATE
on all ten, with mean ATE falling from 21.474 to 10.050~m (53.2\%).

\label{subsec:retrieval_check}
Fig.~\ref{fig:trajectory_satellite_comparison} compares representative
trajectories, showing VIO drift and the benefit of satellite-map
constraints. On FGI and MUN, the marked GNSS cutoff applies only to
VINS-Fusion and SVO-GPS. EdgeVPS attempts local registration throughout the scored interval.
On MUN, five consecutive local failures or a 20-s timer trigger
UltraVPR retrieval. Geometric verification tests the ten highest-ranked
candidates.
After the second takeoff on MUN D5, 10.7~s elapsed between
consecutive successful local registrations. During this gap, a
geometrically verified UltraVPR candidate triggered a CI update that shifted the
estimated IMU position by 1.84~m. Figure~\ref{fig:trajectory_satellite_comparison}(c)
marks three verified retrievals followed by a return to local tracking.

\subsubsection{Fusion Cost}
\label{subsec:backend_cost}

GeoVINS and EdgeVPS replayed TD03 on the same Intel Core
i9-13980HX/RTX~4080 laptop with visualization disabled. Median
backend processing time per call, including the filter update, fell
from 13.260 to 6.482~ms (51.1\%). Median VIO time per frame fell
from 18.292 to 11.822~ms. Map association includes satellite-view
preparation and image matching. The median time per request was
73.305~ms for GeoVINS and 46.496~ms for EdgeVPS
(Fig.~\ref{fig:backend_edge_summary}(c)).
These measurements compare complete systems operating at different
rates (Appendix~\ref{app:settings}).

\subsection{Footprint-Driven Map Access and Low-Altitude Support}
\label{subsec:exp_map_access}
\setcounter{dbltopnumber}{2}
\setlength{\dblfloatsep}{10pt plus 2pt minus 2pt}
\setlength{\dbltextfloatsep}{12pt plus 2pt minus 2pt}
\setlength{\textfloatsep}{12pt plus 2pt minus 2pt}

\subsubsection{Map Storage, Memory, and Preparation Cost}
\label{subsec:exp_map_management}

\begin{figure*}[!t]
\centering
\includegraphics[width=\textwidth]{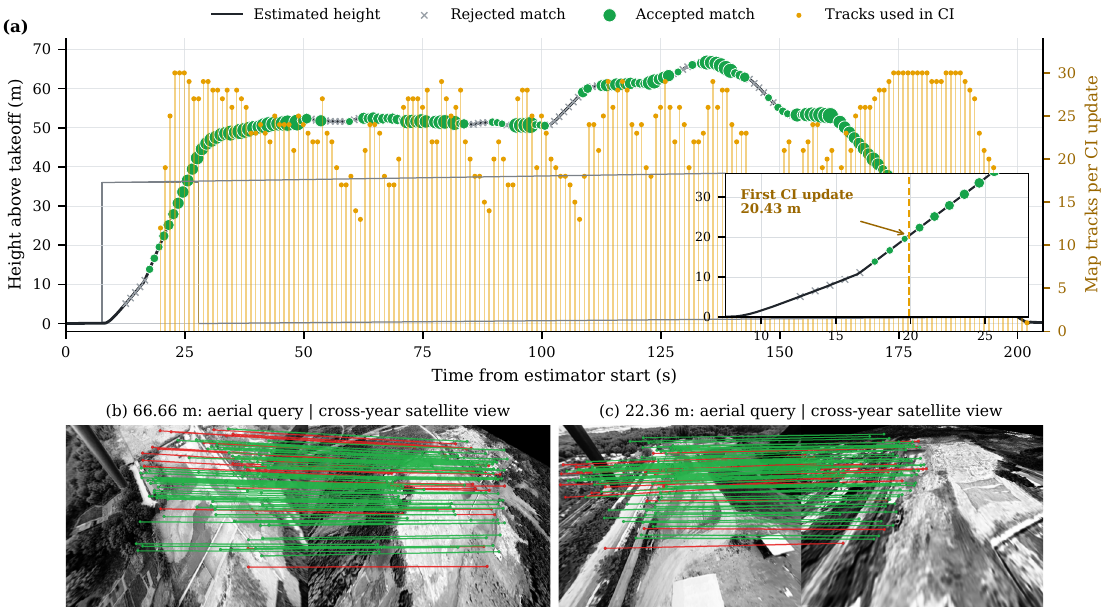}
\caption{Map registration and state updates during takeoff. (a) Replay of the recorded
flight. The first registration passes geometric verification at 13.85~m.
Orange markers count map-associated tracks used in each CI update.
The first update uses 12 tracks at 20.43~m above takeoff. (b,c) Offline R-LG matches between flight
images and cross-year satellite views at 66.66 and 22.36~m above takeoff, respectively.}
\label{fig:low_altitude_satellite_updates}
\end{figure*}

\begin{table}[t]
\centering
\caption{Map storage by evaluation dataset. Total density includes RGB tiles and the elevation raster.}
\label{tab:map_storage}
\fontsize{7.5}{9}\selectfont
\setlength{\tabcolsep}{2.2pt}
\begin{tabular*}{\columnwidth}{@{\extracolsep{\fill}}lrrrrr@{}}
\toprule
Dataset & Area & GSD & RGB & Elev. & Total/area \\
 & (km$^2$) & (m) & (MB) & (MB) & (MB/km$^2$) \\
\midrule
GeoVINS-TD & 26.627 & 0.259 & 88.50 & 1.55 & 3.38 \\
FGI-Masala & 0.246 & 0.250 & 2.68 & 0.68 & 13.66 \\
MUN-FRL D3 & 4.697 & 0.210 & 45.62 & 2.59 & 10.26 \\
MUN-FRL D4 & 5.871 & 0.210 & 49.63 & 3.07 & 8.98 \\
MUN-FRL D5--D6 & 3.388 & 0.210 & 32.39 & 2.02 & 10.16 \\
\bottomrule
\end{tabular*}
\end{table}

Table~\ref{tab:map_storage}
summarizes the RGB pyramids and elevation maps used for trajectory
evaluation, whose combined storage density is 3.38--13.66 MB/km$^2$.
TD01--TD11 share one regional map, the nine FGI flights share another,
and MUN D5--D6 share a map. The released GeoVINS map occupies
9798.76~MB for 20.514~km$^2$. Its overlapping PNG tiles duplicate
imagery along their boundaries. In a separate comparison of two
maps covering the same area, JPEG compression and coarser DEM
sampling reduced storage by 92.4\%, from 859.70 to 65.38~MB.

At runtime, only tiles covering the footprint are loaded
(Sec.~\ref{subsec:hierarchical_map}). To measure the memory savings,
we processed the same 38-frame sequence with the original map and
the compact multiresolution package.
Peak resident memory of the process decreases from 1199.1 to
499.6~MiB (58.3\%). With each map, 36 of the same 38 queries pass
geometric verification (94.7\%). The processing times in Sec.~\ref{subsec:exp_runtime}
include tile loading, stitching, and rendering.

\begin{table}[!t]
\centering
\caption{RK3588 processing times over TD01--TD08.}
\label{tab:runtime_summary}
\footnotesize
\setlength{\tabcolsep}{2pt}
\begin{tabular*}{\columnwidth}{@{\extracolsep{\fill}}lrrrrr@{}}
\toprule
Task & Calls & Rate (Hz) & Period (ms) & Mean (ms) & P95 (ms)\\
\midrule
VIO & 58,687 & 10 & 100 & 45.57 & 67.27\\
Map association & 5,854 & 1 & 1000 & 726.99 & 803.69\\
\bottomrule
\end{tabular*}
\end{table}

\subsubsection{Footprint-Based View Rendering}

\begin{figure*}[!t]
\centering
\includegraphics[width=\textwidth]{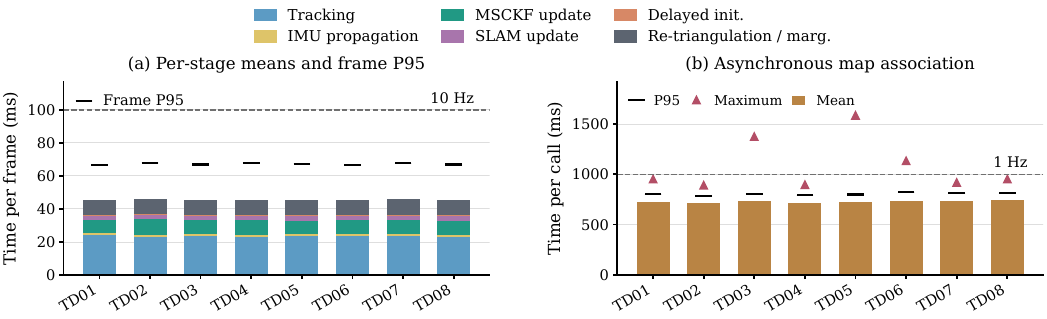}
\caption{Runtime on RK3588 across TD01--TD08. (a) Mean VIO processing
time by stage and per-frame P95. (b) Mean, P95, and maximum latency
of the asynchronous map-association task. All measured frames and
map calls are included.}
\label{fig:rk3588_runtime}
\end{figure*}

\begin{figure}[!b]
\centering
\includegraphics[width=\columnwidth]{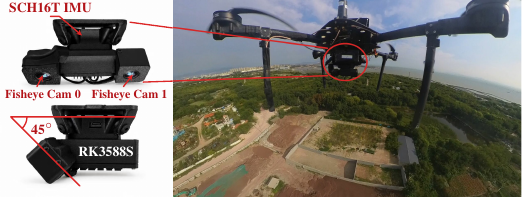}
\caption{The stereo fisheye cameras, IMU, and RK3588S form a single
navigation unit mounted beneath the aircraft. The cameras point
$45^\circ$ below the body horizontal.}
\label{fig:closed_loop_hardware}
\end{figure}

\begin{figure*}[!t]
\centering
\includegraphics[width=\textwidth]{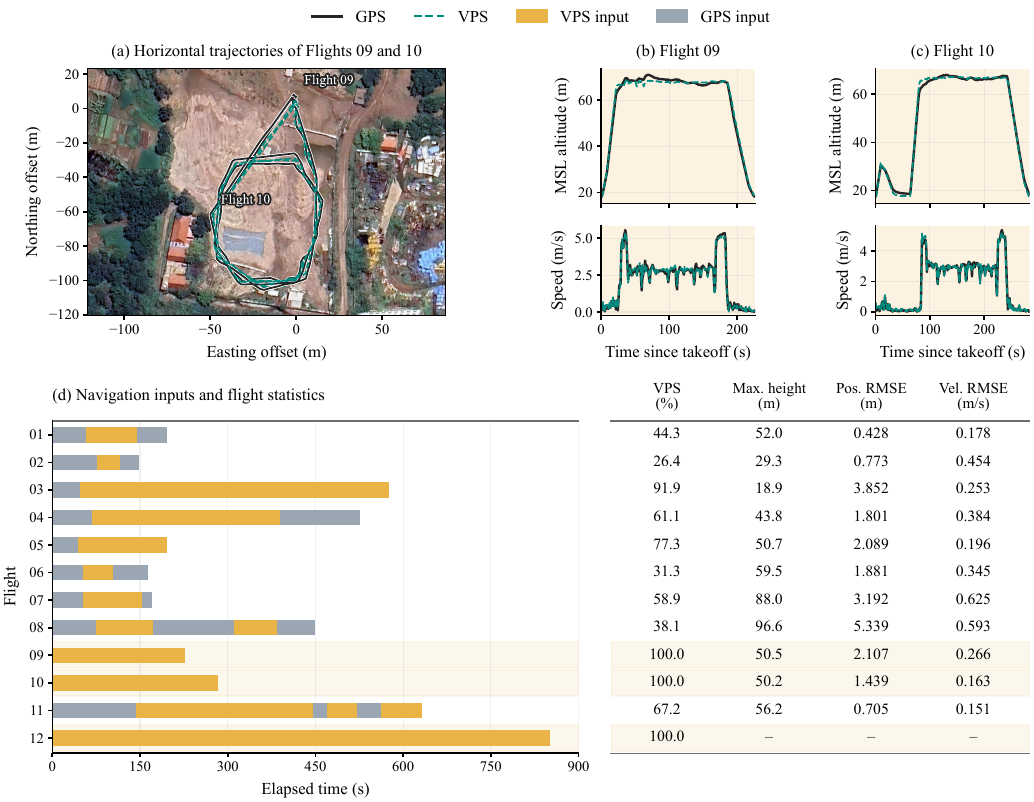}
\caption{Closed-loop flight tests. GPS and VPS denote the receiver
and EdgeVPS estimates, respectively. (a) Horizontal trajectories of
Flights~09 and 10. (b,c) Altitude above mean sea level (MSL) and
horizontal speed from takeoff to landing. PX4 used VPS throughout
both flights. (d) Navigation inputs for all 12 flights. VPS (\%) is
the fraction of the plotted interval with VPS as the navigation input.
Maximum height is relative to takeoff. Horizontal RMSEs are measured
against GPS while VPS is in use. Dashes indicate unavailable values.}
\label{fig:closed_loop_visual_gps}
\end{figure*}

Joint onboard-image rectification and satellite-view rendering increase
successful low-altitude registrations from 23/31 to 31/31 and mean
geometric inliers from 10.3 to 50.7 in the self-collected fisheye
comparison. The rendered reference approximates the oblique ground view
of the inclined camera.
In the takeoff replay (Fig.~\ref{fig:low_altitude_satellite_updates}(a)),
the first registration passed geometric verification at 13.85~m above
takeoff. The first CI update used 12 tracks at 20.43~m.

In one 6~s replay interval between successful local registration
requests, the estimator applies six CI updates. All five intervening
requests are rejected for insufficient matches. The updates following
those requests use 23, 22, 19, 17, and 17 previously georeferenced
VIO tracks, respectively.

\section{Onboard Deployment and \mbox{Closed-Loop Flight Tests}}
\label{sec:onboard}

\subsection{Hardware and Flight-Control Interface}
\label{subsec:exp_onboard}

The onboard navigation unit (Fig.~\ref{fig:closed_loop_hardware})
combines a Shiyuan RK3588S-4P module, a stereo fisheye pair, and a
\mbox{Murata} SCH16T IMU. Its Rockchip RK3588S processor has an NPU
rated at 6~TOPS. Both cameras use \mbox{SmartSens SC233HGS}
global-shutter image sensors and capture color images at 20~Hz.
The stereo calibration specifies \mbox{$1920\times1200$} pixels per
camera and a baseline of approximately 76~mm. The cameras are tilted
$45^\circ$ below the body horizontal to keep the terrain ahead in
view during takeoff and landing. The IMU provides measurements at
approximately 180~Hz. EdgeVPS tracks features at 10~Hz and uses the
intervening IMU measurements to propagate the state.

In the PX4 setup, a CUAV X7 Pro running v1.16.2 received
GNSS measurements from a CUAV C-RTK 9Ps receiver on GPS0. On GPS1,
the RK3588S transmitted EdgeVPS positions in WGS-84 and velocities in
north--east--down coordinates at 10~Hz via UBX. PX4's EKF2 fused the
selected input for flight control. The PX4 log identifies the
selected source by its device ID.

\subsection{Onboard Processing Time}
\label{subsec:exp_runtime}

On the RK3588, EdgeVPS runs VIO at 10~Hz and requests map
association asynchronously at 1~Hz. VIO processing includes feature tracking,
IMU propagation, and state updates. Each map request includes tile
access, view rendering, inference, and geometric verification.
Table~\ref{tab:runtime_summary} reports processing times for TD01--TD08
replayed on the board. The 95th percentile (P95) is defined as the
time at or below which 95\% of calls finish. The P95 values were
67.27~ms for VIO and 803.69~ms for map association, below their
respective periods of 100 and 1000~ms. The longest map request took
1583.33~ms (Fig.~\ref{fig:rk3588_runtime}). VIO continues to publish
estimates while a request is pending.

\subsection{Closed-Loop Navigation from Takeoff to Landing}
\label{subsec:closed_loop_visual_gps}

On Flights~09 and 10, a single position and heading fix initialized
EdgeVPS. The PX4 logs show that the controller selected EdgeVPS
continuously from takeoff to landing on both flights
(226.5 and 283.5~s, respectively, Fig.~\ref{fig:closed_loop_visual_gps}).
VIO supplied the
initial estimates. Once registration succeeded, CI updates used
subsequent observations of map-associated tracks to limit drift.
After alignment to the single-point GNSS reference
(Sec.~\ref{subsec:exp_setup}), horizontal position RMSE was 2.107~m
on Flight~09 and 1.439~m on Flight~10. The corresponding horizontal
velocity RMSEs were 0.266 and 0.163~m/s.

Figure~\ref{fig:closed_loop_visual_gps}(d) summarizes all 12 flights.
EdgeVPS provided the navigation input for 66.4\% of the recorded
time on average, with equal weight per flight. The navigation input
switched between GNSS and EdgeVPS on nine flights.
For flights with a GNSS reference, the mean per-flight horizontal
position and velocity RMSEs during EdgeVPS use were 2.146~m and
0.328~m/s, respectively. These flights covered a total horizontal
distance of 5.45~km. Flight~08 reached 96.63~m above takeoff.
The accompanying video compares onboard estimates with an offline replay.

\FloatBarrier
\section{Conclusion}
\label{sec:conclusion}

EdgeVPS enabled map updates early in the climb by matching rectified
fisheye images to satellite views rendered from the estimated camera pose.
In the takeoff replay, the first map update occurred about 20~m above
the launch point. EdgeVPS assigns map coordinates to existing
VIO tracks so that CI can use subsequent observations to limit drift
between registrations without a separate map-feature tracker.
In closed-loop tests, the flight controller relied on EdgeVPS from
takeoff to landing after a one-time position and heading initialization.
On the hard subset of GeoVINS-TD, the 20-m localization success rate
rose from 22.6\% before distillation (M-LG) to 82.4\% after distillation
(R-LG).
With EdgeVPS, the mean per-sequence 3-D position RMSE is reduced by
20.0\% on GeoVINS-TD and 55.8\% on MUN-FRL relative to GeoVINS.
EdgeVPS was more accurate on all four low-altitude MUN-FRL flights
and GeoVINS on eight of the nine FGI flights.
EdgeVPS also reduced median backend time per call by 51.1\%
relative to GeoVINS. Replacing the original map with a compact multiresolution
map reduced peak resident memory by 58.3\%.
On the RK3588, EdgeVPS delivered 10-Hz navigation estimates
while requesting satellite image registration at 1~Hz.

\appendices
\section{Implementation Settings}
\label{app:settings}

Table~\ref{tab:implementation_settings} summarizes the R-LG training setup,
matcher configurations, and map-access limits. The estimator columns give
the configurations used for MUN D3--D6 and FGI 100-4 in
Table~\ref{tab:td_trajectory_accuracy}.
The TD03 laptop timing comparison uses GeoVINS at approximately 20-Hz VIO
and 10-Hz map association, and EdgeVPS at 10 Hz and 1 Hz, respectively.
The reported processing latencies are per-call statistics at these operating
configurations.

\begin{table}[!t]
\centering
\caption{Key training and implementation settings.}
\label{tab:implementation_settings}
\footnotesize
\setlength{\tabcolsep}{3pt}
\renewcommand{\arraystretch}{1.14}
\begin{minipage}[t]{\columnwidth}
\vspace{0pt}
\centering
\begin{tabular}[t]{@{}p{0.55\linewidth}p{0.40\linewidth}@{}}
\toprule
\multicolumn{2}{c}{\textit{R-LG distillation}} \\
\midrule
Training pairs / epochs / batch size & 11,933 / 4 / 4 \\
Keypoints per image & 512 \\
Positive / unmatched budgets $B_P/B_U$ & 160 / 160 \\
Candidate count $K$ & 8 \\
Candidate radius $r$ / width $\sigma$ & 24 / 6 px \\
Cycle threshold $r_c$ & 6 px \\
Minimum quality $q_{\min}$ & 0.05 \\
Retention radius $r_{\mathrm{ret}}$ & 8 px \\
Loss weights $(\lambda_a,\lambda_d,\lambda_r)$ & $(1.0,0.25,0.2)$ \\
Optimizer / weight decay & AdamW / $10^{-4}$ \\
Learning rate, epochs 1--3 / 4 & $10^{-6}$ / $5\times10^{-7}$ \\
\midrule
\multicolumn{2}{c}{\textit{Matcher and map configurations}} \\
\midrule
TD/FGI/MUN single-pair LG evaluation & $640\times480$, 2000 keys, FP16 \\
OrthoLoC/MovingDrone sparse evaluation & 512 keys, FP32 \\
RKNN LG latency evaluation & $640\times480$, 500 keys \\
RGB tile size & $512\times512$ px \\
Canvas coarsening threshold & 3000 px \\
\bottomrule
\end{tabular}
\end{minipage}
\par\vspace{6pt}
\begin{minipage}[t]{\columnwidth}
\vspace{0pt}
\centering
\begin{tabular}[t]{@{}p{0.48\linewidth}ccc@{}}
\toprule
Parameter & \shortstack{MUN\\D4--D5} & \shortstack{MUN\\D3, D6} & \shortstack{FGI\\100-4} \\
\midrule
Maximum camera clones & 13 & 13 & 11 \\
Maximum active SLAM points & 50 & 50 & 50 \\
Maximum stored map points & 30 & 30 & 30 \\
SLAM points per update & 25 & 25 & 25 \\
Tracked points per camera & 350 & 350 & 400 \\
Matcher input (px) & \multicolumn{3}{c}{$1024\times768$} \\
Map noise $\sigma_h$ (m) & 1.0 & 1.0 & 0.1 \\
Map noise $\sigma_u$ (m) & 2.0 & 2.0 & 3.0 \\
CI weight $\omega_x$ & 0.99 & 0.98 & 0.98 \\
CI weight $\omega_s$ & 0.01 & 0.02 & 0.02 \\
Map-point covariance multiplier & 1.0 & 1.0 & 1.0 \\
Map-track pixel noise (px) & 5 & 5 & 5 \\
\midrule
\multicolumn{4}{c}{\textit{MUN retrieval-assisted recovery}} \\
\midrule
Retrieved candidate count & \multicolumn{3}{c}{10} \\
Local failures before retrieval & \multicolumn{3}{c}{5} \\
Periodic retrieval interval (s) & \multicolumn{3}{c}{20} \\
\bottomrule
\end{tabular}
\end{minipage}
\end{table}

The CI weights in Table~\ref{tab:implementation_settings} are fixed for each
configuration. Map association is scheduled at 1 Hz in the listed MUN and
FGI runs. The MUN configurations check CI at each processed image, with a
15-Hz tracking limit, whereas FGI uses a separate 1-Hz CI limit with 16-Hz
tracking. A CI update requires at least one accepted observation of a track with a
stored map position. Two consecutive pixel-gate failures end the map association for that
track. The 5-pixel noise parameter models reprojection error for these tracks. FGI also
limits a single CI position correction to 5 m. If the estimator lacks enough
observations for a CI update for more than 5~s, it may skip the pixel
gate for recovery. This requires a verified registration with more
than 50 inliers and a query image captured no more than 1.5~s before
the current filter time. The minimum track
count and any applicable correction limit still hold.

For distillation, each image is independently resized to a longest side of
640 pixels, rounding the shorter side to a multiple of eight. SuperPoint uses
these images without further resizing. Cached teacher endpoints are
converted to the resized satellite coordinates for sparse-target
construction. The radii $r$ and $r_{\mathrm{ret}}$ and width $\sigma$ in
Table~\ref{tab:implementation_settings} use this pixel scale, whereas the
cycle threshold $r_c$ uses the original aerial-image pixels. Coordinate
normalization is applied only to the keypoints passed to LightGlue.

\IEEEtriggeratref{44}

\end{document}